%% file: paper1.tex
\documentclass{article}
\usepackage{microtype,graphicx,booktabs,float,placeins}
\usepackage{hyperref}
\usepackage[preprint]{icml2027}
\usepackage{amsmath,amssymb,amsthm}
\graphicspath{{figures/}}
\newcommand{\E}{\mathbb{E}}
\newcommand{\prob}{\mathbb{P}}
\DeclareMathOperator{\Var}{Var}
\DeclareMathOperator{\Cov}{Cov}
\DeclareMathOperator{\Brier}{BS}
\newtheorem{proposition}{Proposition}[section]
\newtheorem{corollary}[proposition]{Corollary}
\newcommand{\icmlauthorblock}[1]{\begin{icmlauthorlist}#1\end{icmlauthorlist}}
\makeatletter
\newcommand{\icmlcopyright}[1]{%
  \global\icml@noticeprintedtrue
  \fancyfoot[L]{\footnotesize #1}%
  \fancypagestyle{plain}{%
    \fancyhf{}%
    \renewcommand{\headrulewidth}{0pt}%
    \fancyfoot[L]{\footnotesize #1}%
    \fancyfoot[C]{\thepage}%
  }%
}
\makeatother
\newenvironment{icmldisclaimer}
  {\par\smallskip\noindent\begin{minipage}{\linewidth}\footnotesize\ignorespaces}
  {\end{minipage}\par\smallskip}
\hypersetup{pdfauthor={Biswa Sengupta, Jinhua Wang},pdfsubject={Research on action-conditioned world models}}
\icmltitlerunning{One Touch, Two Futures}
\begin{document}
\twocolumn[
  \icmltitle{One Touch, Two Futures:\texorpdfstring{\\}{ }%
    Counterfactual Evaluation and Calibration for Contact World Models}
  \icmlauthorblock{%
    {\bfseries Biswa Sengupta\qquad Jinhua Wang\qquad }\\[2pt]
    Forward Deployed Experts, JPMorgan Chase \& Co.\\[1pt]
    \texttt{\{biswa.sengupta, jinhua.wang\}@jpmorgan.com}}
  \icmlkeywords{World Models, Physical Counterfactuals, Contact Dynamics}
  \vskip 0.10in
]
\icmlcopyright{\copyright\ 2027 JP Morgan Chase \& Co. All rights reserved}

\input{tables/study_numbers.tex}
\input{tables/study_a6000_tables.tex}
\input{tables/proof_counts.tex}

\begin{abstract}
A contact world model can predict each action's outcomes and still
give a touch too much weight when forecasting an untried action.
SWAP (Shared World, Alternate Patch) tests that update using one
observed touch and two replays of the same target action. Sharing
or redrawing the local friction field at fixed bulk mechanics
isolates local evidence while preserving action marginals. The
paired score measures squared update error relative to its oracle.
Lean verifies the population target and relates the score gap to
fit variance and commitment regret. On registered ManiSkill holdouts, state and frozen
V-JEPA~2.1 readouts detected local evidence and overstated its size.
On fresh groups the factorized model still overshot, and adding
the paired loss gave no clear improvement. Fitting the observation
likelihood and gating the update by geometry each reduced update
size and improved matched scores against their respective controls
on all fresh splits. Recovery on the short-field shift remained
poor. In live control, using the touch improved reward at fixed
probe cost. Carrying beliefs helped with a simulator-supervised
mechanics prior, while the joint model's learned bulk belief barely
changed across contacts. These results show why contact world
models need separate tests of update calibration and persistent
beliefs.
\end{abstract}

\begin{icmldisclaimer}
This paper was prepared for informational purposes by the Forward
Deployed Experts group of JP Morgan Chase and its affiliates (`JPMC')
and is not a product of the Research Department of JP Morgan. JP Morgan
makes no representation, warranty or undertaking whatsoever and disclaims
all liability for the completeness, accuracy or reliability of the
information contained herein. This document is not intended as investment
research or investment advice, or a recommendation, offer or solicitation
for the purchase or sale of any security, financial instrument, financial
product or service, or to be used in any way for evaluating the merits of
participating in any transaction, and shall not constitute a solicitation
under any jurisdiction or to any person, if such solicitation under such
jurisdiction or to such person would be unlawful.
\end{icmldisclaimer}

\section{Introduction}

A robot drags a block and feels it slip. That reading says something
about the object as a whole and something about the patch the drag
touched. The object's mechanics can matter at the next contact. The
patch matters to the extent that the next action encounters related
local friction. A world model needs to decide how much of the reading
should carry into the next prediction. Matching the outcome
distribution of each action leaves this update undetermined, even
when the unconditional distribution of the paired outcome difference
is also known (Proposition~\ref{prop:marginals}).

\begin{figure*}[t]
\centering
\includegraphics[width=\textwidth]{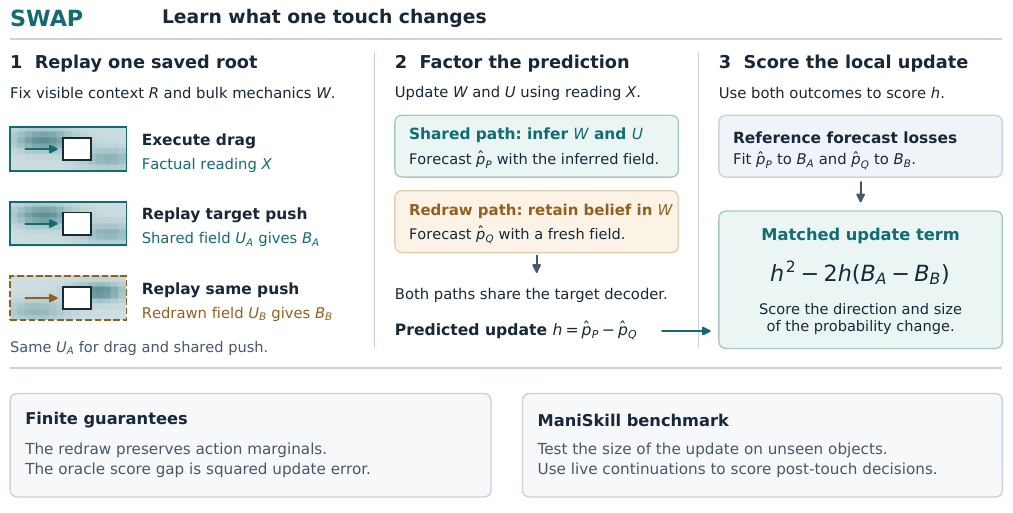}
\caption{One touch, two futures. Restore the same state for the same
target action. The shared future keeps $U_A$ and the redraw uses a
fresh $U_B$ at fixed $W$. Both forecasts condition on the factual
reading and use the same bulk posterior. The paired outcomes give
an observable score for the local update and supervision for the
factorized reference model. The held-out score tests the size of
the fitted update.}
\label{fig:benchmark}
\end{figure*}

SWAP makes the missing update observable in a simulator
(Figure~\ref{fig:benchmark}). Given one factual drag, we replay the
\emph{same} target push from the saved state with the original local
field and with a fresh field drawn at fixed bulk mechanics. The redraw
keeps what the reading reveals about the bulk mechanism $W$ and breaks
the within-mechanism dependence on the factual field $U$. The two
futures have the same pre-touch success distribution. Their conditional
success probabilities can differ, and the observed target difference
supervises that local update.

SWAP contributes a paired evaluation and a reference model to
explain it. The held-out score credits agreement with local evidence
and charges for update size. Its population gap from the oracle is
exactly squared update error. The same construction gives a proper
population training objective for the two forecasts and their
difference. Lean checks the finite redraw and the full excess-risk
identity. The guarantee concerns forecast probabilities on supported
readings. Distinct latent parameterizations can attain those same
probabilities (\S\ref{sec:training} and Appendix~\ref{app:lean}).

The registered ManiSkill results expose two different failures.
\textbf{Calibrating the local update.} A slip-based model improves
shared-outcome Brier error while overshooting the local update. On
fresh groups, adding the paired loss to the same factorized model
still leaves a negative matched score and gives no clear improvement
over the loss without it. An observation-likelihood term and a
geometry gate each shrink the update and improve their matched
comparisons across the fresh splits. Those gains can coexist with
poor absolute recovery under field shift.

\textbf{Learning persistent beliefs.} In live tests, the reading
improves commitment decisions at the same probe cost. Across contacts,
carrying a simulator-supervised mechanics posterior also improves
reward. The jointly trained model's learned bulk posterior changes
little, and carrying it gives no clear gain over resetting it. Good
single-contact forecasts and a latent slot labeled persistent leave
open whether later feedback will update that slot in a useful way.

\section{Related work}

\paragraph{Evidence across actions.}
CoPhy and Filtered-CoPhy infer hidden causes from factual trajectories
\citep{baradel2020,janny2022}, and structural assumptions can identify
cross-world correspondences \citep{nasr2023}. Counterfactual JEPAs reuse
smooth residuals \citep{balestriero2026}, Twin Rollouts shares model
noise across branches \citep{ma2026}, and OneWorld and WhatIf share
physics across actions \citep{he2026,yang2026whatif}. SWAP specifies a
physical reference law for this coupling. The reference shares bulk
mechanics and redraws the local field, making the extra contribution
of local evidence measurable.

\paragraph{Paired physical evaluation.}
Fork-JEPA uses same-state action pairs for effect prediction
\citep{wu2026fork}, while an event-deletion control tests evidence
transport in driving \citep{zhang2026driving}. Other benchmarks target
marginal contact effects, action sensitivity, force response, and
interventions \citep{kim2026,xue2026acwm,li2026physresponse,zhang2026uatu}.
A diagnostic ladder studies how effect information survives
representation and rollout \citep{okita2026ladder}. In our paired test,
the factual reading and target action are fixed, and the dependence
between them changes at fixed marginals. This gives a score for the
size of a fitted conditional update and a control for what the
representation retains.

\paragraph{Inference for control.}
Sophisticated inference plans over future beliefs
\citep{friston2021sophisticated}, and active model selection values
observations that distinguish explanations \citep{friston2026reasoning}.
We test the live decision value of conditioning on a reading and
carrying a persistent belief. Bonus and search ablations then measure
what more elaborate planners add for the same predictive model.

\section{SWAP counterfactual evaluation}
\label{sec:theory}

The two futures define a population target and a held-out score
for any frozen predictor of the local update. The factorized model
uses the same two predictive laws, so the benchmark can directly test
what its population objective buys in a fitted model.

\paragraph{The shared and redrawn paths.}
Fix a visible context $R=r$, a probe $a_0$, and a target $a_1$.
The model has prior $\pi_\theta(w\mid r)$ for persistent mechanics
and $m_\theta(u\mid r,w)$ for the local field. The same action-conditioned
decoders are used in both paths. Write $q_\theta(x\mid r,w,u,a_0)$
for the factual likelihood and $b_\theta(r,w,u,a_1)$ for target success
probability. Given $(r,w,u)$ the action outputs have independent
decoder noise. The simulator case uses deterministic outcomes given
its full hidden inputs. Let $\Pi_\theta(w,u\mid r,x)$ be the posterior
from the factual likelihood, prior and field model, and define
$\bar b_\theta(r,w)=\E_{u\sim m_\theta(\cdot\mid r,w)}
[b_\theta(r,w,u,a_1)]$. The predictions are
\begin{align}
 \hat p_P(r,x)&=\E_{\Pi_\theta(w,u\mid r,x)}[b_\theta(r,w,u,a_1)],\\
 \hat p_Q(r,x)&=\E_{\Pi_\theta(w\mid r,x)}[\bar b_\theta(r,w)],\\
 h_\theta(r,x)&=\hat p_P(r,x)-\hat p_Q(r,x).
 \label{eq:fract-update}
\end{align}
The shared path sends the inferred local field to the target decoder.
The redraw path retains the same bulk posterior and integrates the
target over a fresh $u'$ from $m_\theta(\cdot\mid r,w)$. Both paths
retain information about $W$ from the probe.

Let $P$ and $Q$ denote the true shared and independent-field laws in
the benchmark. The same construction gives
\begin{equation}
 Q(x,b\mid r,w)=P(x\mid r,w)P(b\mid r,w).
 \label{eq:independent}
\end{equation}
Lean checks the simulator redraw law and the finite model forward pass
separately. Averaging either forecast over the model's predictive
reading law recovers the same pre-touch target marginal. Both forecasts
lie in $[0,1]$, and their difference vanishes if the reading likelihood
or target decoder is constant in $u$ within each $w$. For control, a
continuation decoder uses the selected probe's actual end state
(\S\ref{sec:planning}).

\subsection{Observable local dependence}

Write $p_P(r,x)=\E_P[B\mid r,x]$ and $p_Q(r,x)=\E_Q[B\mid r,x]$. For the same $(r,w,x)$, define
\[
 Z=\E_P[B\mid R,W,X]-\E_P[B\mid R,W].
\]
The conditional Brier score $\Brier_{P,r}(p)=\E_P[(B-p(R,X))^2\mid R=r]$ is mean squared probability error. The gain from knowing the local relation at fixed $W$ is $\E_P[Z^2\mid r]$. The observable gain answers how much of that relation survives when the model knows only the visible context and the factual reading.

\begin{proposition}[Local-coupling projection]
\label{prop:projection}
For almost every $r$, the excess Brier of the independent-field oracle on clean paired data is
\begin{align}
 G(r)
 &:=\Brier_{P,r}(p_Q)-\Brier_{P,r}(p_P) \nonumber\\
 &=\E_P\big[(p_P-p_Q)^2\mid r\big] \label{eq:gain}\\
 &=\E_P[Z^2\mid r]-\E_P[\Var_P(Z\mid R,X)\mid r].
 \label{eq:projection}
\end{align}
In particular $0\leq G(r)\leq \E_P[Z^2\mid r]$. The upper bound is attained when $Z$ is determined by $(r,X)$, up to conditional almost-sure equality.
\end{proposition}

\begin{proof}
Both branches see the same reading and consequently infer the same bulk
mechanism distribution. In the independent branch the reading has no further
effect once $W$ is fixed. Thus $p_Q(r,x)=\E_P[\E_P[B\mid r,W]\mid r,x]$,
and the observable update $p_P-p_Q$ is the average of $Z$ over that common
posterior. Squared-error loss around the conditional mean adds exactly the
squared difference between the two forecasts. The law of total variance
then subtracts the part of $Z$ that still varies among the mechanisms
consistent with the reading, giving \eqref{eq:projection}.
\end{proof}

The loss term can remove the entire local effect. If $W$ and $X$ are independent fair bits and $B=X\oplus W$ under $P$, then $\E_P[Z^2\mid r]=1/4$ and $p_P=p_Q=1/2$. Averaging over $W$ cancels the signed update. An experiment that measures dependence only within known mechanisms can therefore overstate what the model can recover.

\begin{figure*}[t]
\centering
\includegraphics[width=\textwidth]{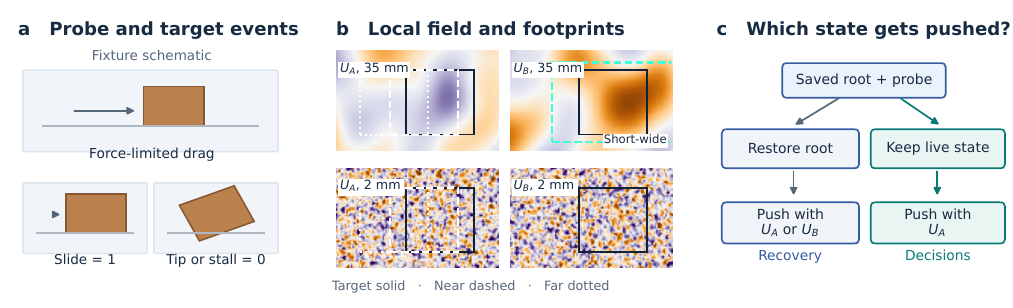}
\caption{A single physical fixture separates recovery from control.
(a) Schematic of the force-limited drag and slide-before-tip target.
(b) Pilot draws of the original and redrawn local fields on a common
log-friction scale, before pad averaging. Near and far outlines mark
the initial probe footprints. The cyan short-wide footprint shows
how geometry alters the sampled field. (c) Both recovery futures
start from the saved state. The control policy faces the live state
left by its probe.}
\label{fig:gpu-fixture}
\end{figure*}

\subsection{Matched score and population guarantee}
\label{sec:observable-score}

The physical control supports an estimator that uses both regimes on the same test roots. Let $B_A$ be the shared-field target and $B_B$ the independent-field target for the same factual reading $X$. Then
\[
 \E[B_A-B_B\mid R,X]=p_P(R,X)-p_Q(R,X)=:\delta(R,X).
\]
The two targets can be statistically dependent. Their conditional means suffice.

\begin{proposition}[Held-out score for recoverable dependence]
\label{prop:lower}
For a fitted update $h(R,X)$ frozen independently of the test draw, define
\begin{equation}
 S_h=2h(R,X)(B_A-B_B)-h(R,X)^2 .
 \label{eq:lower}
\end{equation}
Its conditional expectation is $G(r)-\E[(h-\delta)^2\mid r]$. It attains $G(r)$ at $h=\delta$ and loses only a squared estimation error.
\end{proposition}

\begin{proof}
For a fixed reading, the paired target difference averages to the true
probability update $\delta$. The score therefore averages to
$2h\delta-h^2=\delta^2-(h-\delta)^2$. Averaging over readings gives the
oracle value minus the fitted update's squared error. The same step holds
when the targets are dependent because it uses only their conditional means.
\end{proof}

We score $h=\hat p_P-\hat p_Q$ from heads with the same architecture trained
on shared and independent targets. The expected score lower-bounds the
oracle gain. A finite estimate can be negative. The inputs at test time
are the visible context and factual reading; the evaluator uses both
matched target outcomes.

\begin{figure*}[t]
\centering
\includegraphics[width=\textwidth]{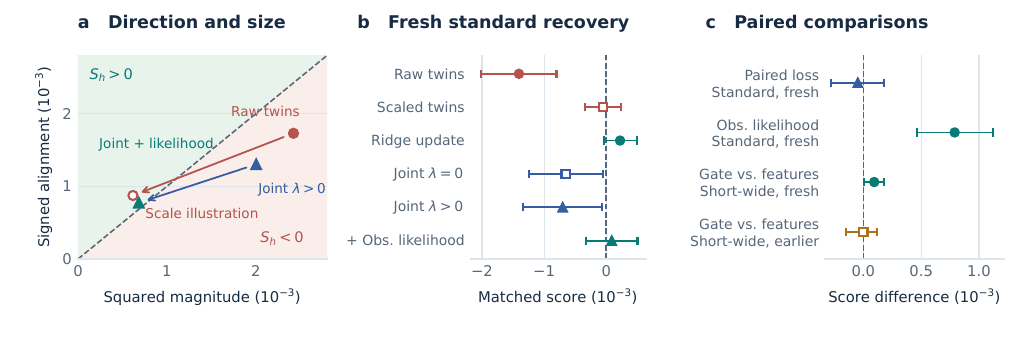}
\caption{The local update is easier to detect than to size. (a)
A fitted update has positive expected score when signed alignment
exceeds its squared magnitude. The hollow point illustrates common
shrinkage of the Stage~1 twins. The joint model is scored on the fresh
Stage~2 standard groups. (b) Frozen state estimators on those same
fresh roots. (c) The primary paired-loss effect, the observation likelihood
on standard blocks, and the geometry gate on short-wide blocks. The earlier gate
comparison reuses Stage~1 groups and is retrospective. Whiskers give
pointwise group-bootstrap intervals. Full scores are in
Tables~\ref{tab:gpu-recovery} and~\ref{tab:gpu-stage2-recovery}.}
\label{fig:gpu-recovery}
\end{figure*}

\paragraph{Finite implementation.}
A finite realization uses bulk and field embeddings with categorical
prior weights. The field weights and decoder outputs depend on the
bulk embedding. The observation likelihood is evaluated on the
selected state or video readout, and the target decoder outputs a
Bernoulli probability. Summing over the two sets of embeddings gives
the exact posterior and both predictions for any readout with positive
likelihood. Each training row supplies the visible context, actions,
factual readout and both target labels. The paired objective can train
these probabilities without recovering unique latent embeddings.

\paragraph{A reference objective with a known population optimum.}
\label{sec:training}
For the factorized reference model, we fit the two forecast levels
with Brier losses and test the effect of adding the matched term,
\begin{align}
 \ell_\lambda(\theta)
 &= (B_A-\hat p_P)^2+(B_B-\hat p_Q)^2
    -\lambda S_{h_\theta}, \quad \lambda\ge 0 .
 \label{eq:fract-training}
\end{align}
The paired term directly rewards a well-sized local update. Equivalently
it is $\lambda(h_\theta-(B_A-B_B))^2$ up to a label-only constant.
The individual forecast terms target the probability levels, including
the bulk baseline. Let $\mathcal L_\lambda=\E[\ell_\lambda]$
and let $\mathcal L_\lambda^\star$ be its value at the two oracle
probabilities. The Brier identity and Proposition~\ref{prop:lower} give
\begin{align}
 \mathcal L_\lambda-\mathcal L_\lambda^\star
  &=\E\big[(\hat p_P-p_P)^2+(\hat p_Q-p_Q)^2\\[-1mm]
  &\phantom{=\E\big[}+\lambda(h_\theta-\delta)^2\big].
 \label{eq:fract-risk}
\end{align}
Thus, when the oracles are realizable, the population minimum recovers
both conditional probabilities and their local difference on supported
readings for every $\lambda\geq 0$. The paired weight changes the
penalty on update error while retaining the same realizable optimum.
Lean checks the loss equivalence, excess risk, and equality condition.
The objective determines forecast probabilities at its realizable
optimum. Latent parameterizations with those forecasts remain
indistinguishable to the loss. In particular, a constant redraw
forecast admits an equivalent model with a singleton bulk state
(Proposition~\ref{prop:trivial-bulk}).

\paragraph{From supervision to the two tests.}
The first evaluation fits shared and redrawn forecasts as twin heads,
then chooses the update scale on validation. Direct ridge regression
of $B_A-B_B$ tests the paired term without fitting forecast levels.
A bulk-only reference uses simulator labels during training to
implement a redraw predictor. Together these fits ask whether the
local signal can be recovered and whether the update size matters.
The second evaluation fits the explicit $W,U$ model with and without
the paired term in Eq.~\eqref{eq:fract-training}. The shared
architecture, training seeds and fresh test roots isolate the extra term.
Two secondary variants act on different parts of the predictor.
The observation term adds the negative log predictive likelihood
of the factual reading, normalized by its dimension, with weight
$\gamma$. The geometry variant tests whether a gate on the local
update helps beyond giving the predictors geometry features.
It uses $\hat p_Q+\alpha(r)h$, where $\alpha(r)\in[0,1]$ is held
fixed across readings. This preserves the pre-touch marginal
(Appendix~\ref{app:lean}).

\paragraph{Separating alignment and magnitude.}
Let $f=\hat p_P$, $g=\hat p_Q$, $h=f-g$, and
$D_J=\Brier_{J,r}(g)-\Brier_{J,r}(f)$ for test regime $J\in\{P,Q\}$.
Since $(B-g)^2-(B-f)^2=2hB+g^2-f^2$ and the input law is shared,
\begin{equation}
 \E[S_h\mid r]=\underbrace{D_P-D_Q}_{2\E[h\delta\mid r]}
              -\underbrace{\E[h^2\mid r]}_{\text{squared update magnitude}}.
 \label{eq:alignment}
\end{equation}
The shared-test improvement $D_P$ includes the baseline gap $D_Q$ that
also exists when local dependence is removed. Subtracting $D_Q$ gives
signed agreement with the local update. The matched score further
charges the size of the update. The score is positive exactly above
the diagonal in Figure~\ref{fig:gpu-recovery}(a).
Appendix~\ref{app:update} gives the condition for a frozen scale to
fail under transfer and extends the score to contact modes.

\paragraph{Value lost through sensing.}
Let $H=e(R,X)$ be a deterministic encoding of the same factual input in both regimes. Write $G_X(r)$ and $G_H(r)$ for the oracle observable gains using $X$ and $H$, respectively. The tower property gives the encoded update $\delta_H=\E[\delta(R,X)\mid R,H]$ under the shared input law. Orthogonal projection yields
\[
 G_X(r)-G_H(r)=\E[(\delta(R,X)-\delta_H)^2\mid R=r].
\]
For nested readings, the fitted-score gap equals this oracle loss
plus the coarse fit's squared update error minus the fine fit's
squared update error. Appendix~\ref{app:lean} states the scope of this
Lean-checked decomposition.

\section{One benchmark for recovery and control}
\label{sec:methods}

\paragraph{One physical fixture.}
In CUDA ManiSkill \citep{tao2024maniskill}, a force-limited drag reads
a block's friction through a moving contact footprint
(Figure~\ref{fig:gpu-fixture}). The persistent state contains mass,
centre of mass and bulk friction. The local state is a log-friction
field in material coordinates. The target push succeeds if the block
slides before tipping. For recovery, both pushes restore the saved
state and vary the field. For control, the push starts from the actual
state reached by the chosen probe. This makes it possible to score
evidence in matched replays and evaluate decisions on the outcomes
the policy actually faces.

\begin{figure*}[t]
\centering
\includegraphics[width=\textwidth]{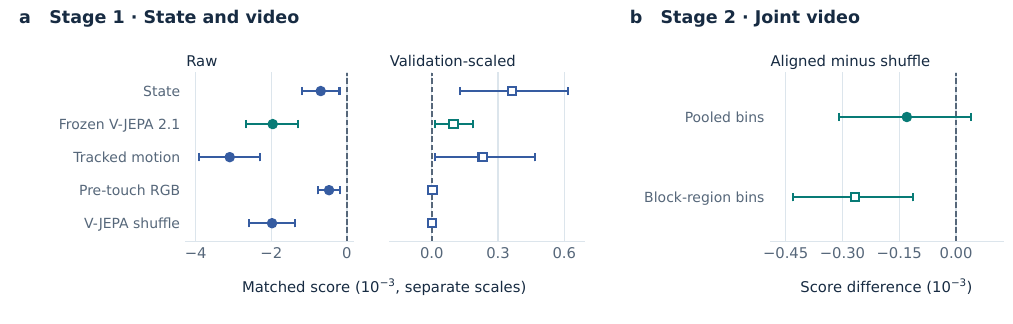}
\caption{Frozen video carries a signal whose value depends on the
readout. (a) Raw and validation-scaled matched scores for Stage~1
standard blocks, on separate axes. (b) Fresh Stage~2 standard blocks
with the same joint video model trained on aligned or shuffled
readings. Shuffles stay within group, visible context and bulk
mechanism. The comparisons test reading-specific recovery beyond
context and bulk. Whiskers give pointwise group-bootstrap intervals.
State-normalized Stage~1 scores and full Stage~2 comparisons are in
Tables~\ref{tab:gpu-recovery-scale} and~\ref{tab:gpu-stage2-video}.}
\label{fig:gpu-visual}
\end{figure*}

\paragraph{Two stages, one scoring protocol.}
Stage~1 tests paired recovery from slip, state scalars and frozen
V-JEPA~2.1 features, with near/far and within-mechanism shuffle
controls. It also tests live adaptation, calibration and belief
retention. Stage~2 freezes the joint-model ablations and evaluates
them on fresh object/material groups, with state-only live heads
trained on development data. Reused Stage~1 cohorts check
consistency and are explicitly retrospective. Both stages train on
standard geometry and test shorter, wider blocks without refitting.
The short-field transfer changes correlation length on matched roots.
It also reduces effective friction variation through pad averaging
(Appendix~\ref{app:a6000-stage2}).

\begin{figure*}[t]
\centering
\includegraphics[width=\textwidth]{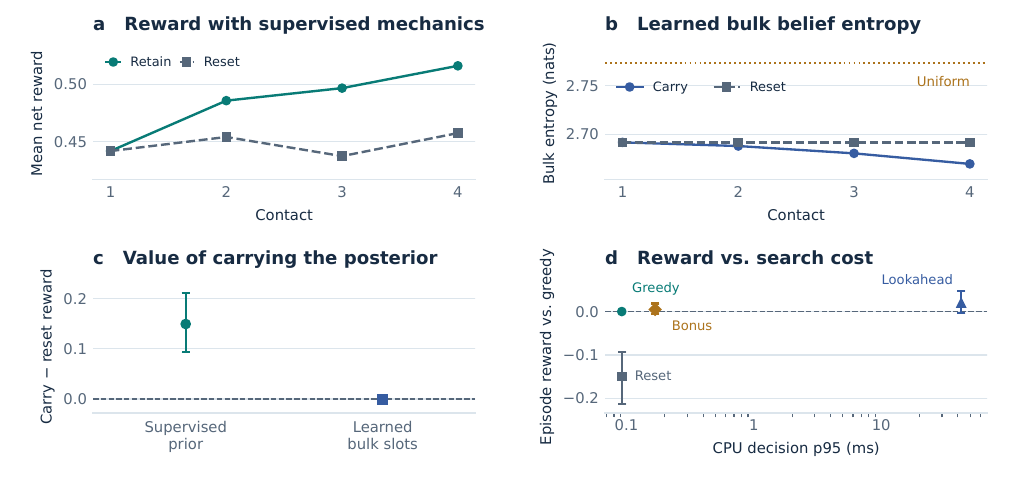}
\caption{The learned bulk belief barely moves across contacts.
(a) Stage~1 reward by contact under a simulator-supervised mechanics
prior. (b) Entropy of the learned bulk belief before each fresh
Stage~2 contact, with the uniform-entropy reference and the reset
policy. (c) Carry minus reset in net episode reward. Each point is
a within-model contrast on its own holdout. (d) Stage~1 reward
relative to greedy against CPU decision latency. Whiskers in (c)
and (d) give pointwise paired group-bootstrap intervals.}
\label{fig:gpu-control}
\end{figure*}

\section{When fitted counterfactual updates overshoot}
\label{sec:results}

\paragraph{Detection and calibration are different tests.}
On the initial standard-block holdout, the near state readout aligns
with the paired target difference. It beats the far and
within-mechanism shuffle controls, and the shared and redrawn outcome
rates pass the marginal audit. The raw update is too large to improve
on a zero local update. The slip-bit comparison shows the blind spot
directly. Its Brier score on shared outcomes improves even as its
matched score is negative. Validation scaling and direct ridge
regression recover local signal on the standard blocks
(Figure~\ref{fig:gpu-recovery} and Table~\ref{tab:gpu-recovery}).

\paragraph{A proper population loss leaves a finite-fit gap.}
On fresh standard groups, both joint fits align with the local
evidence and move the forecast too far. Both score below the zero
update. The registered comparison with and without the paired term
gives no clear improvement. Validation-scaled twins and ridge
score higher on the same roots, with uncertain absolute recovery.
Proposition~\ref{prop:bias-variance} splits the oracle score gap
into squared bias and fit variance. Even an unbiased estimator
has negative expected score when its integrated variance exceeds
the oracle signal. The ablation measures overshoot directly
(Figure~\ref{fig:gpu-recovery} and Table~\ref{tab:gpu-main}).

\paragraph{Likelihood and geometry improve update calibration.}
Adding the observation likelihood reduces squared update magnitude
and improves the matched score on every fresh split relative to its
unregularized counterpart. A geometry gate also shrinks the update
and improves the paired comparison against geometry features alone
on each fresh split. The observation term targets the marginal
reading law and leaves latent posterior concentration
underdetermined (Appendix~\ref{app:reading-likelihood}).
These are secondary comparisons with pointwise intervals. On fresh short-wide blocks the gated model achieves
positive absolute recovery. The gate contrast on the earlier
short-wide cohort is inconclusive. In the short-field shift every
fitted arm still has a negative point estimate. The primary model
also loses signed alignment, illustrating the limit of shrinkage
when local evidence itself becomes harder to detect
(Tables~\ref{tab:gpu-main} and~\ref{tab:gpu-stage2-recovery}).

\paragraph{Visual evidence survives, with a readout bottleneck.}
On the Stage~1 standard holdout, frozen V-JEPA~2.1 features give
an aligned update, and validation scaling yields a positive matched
score below the state reference on the same roots. The positive
recovery does not persist across the frozen transfer splits. In the
fresh Stage~2 comparison, the joint video fits make smaller updates,
and the pooled fit retains signed alignment. Neither pooled nor
block-region readouts show a recovery gain over within-mechanism
shuffles. The two results probe different fitted readouts on
different holdouts (Figure~\ref{fig:gpu-visual}). In separate Stage~1
live tests, the binned V-JEPA reading improves reward over its
shuffle and over skipping, with a lower reward than binned state.
A development-only linear head predicts the reading more accurately
than the quantizer, motivating a held-out supervised readout test
(Appendix~\ref{app:a6000-visual}).

\section{When a learned belief helps control}
\label{sec:planning}

The recovery score measures a local update under restored dynamics.
A policy uses the whole factual reading and faces the live
continuation. We test when this evidence improves commitment, when
it is worth carrying across contacts, and what extra planning adds.

\subsection{What the reading changes}

\paragraph{One touch can change whether to commit.}
Let $V_{\rm ad}$ and $V_{\rm pre}$ be the best gross payoffs for the
same executed probe when the terminal choice is made after or before
its reading. Let $V_{\rm skip}$ be the best payoff without a probe.
The net improvement relative to skipping is
\[
 \underbrace{V_{\rm ad}-V_{\rm pre}}_{\text{adaptation}}
 +\underbrace{V_{\rm pre}-V_{\rm skip}}_{\text{physical change}}-c(a).
\]
Executing the same drag in both arms fixes the physical continuation
and cost. Using the reading lowers live Brier error and raises net
reward on the same targets. The reward gain comes from trials where
the two policies make different commit-or-abstain decisions
(Table~\ref{tab:gpu-boundary-impact}). The finite oracle result
explains why. Adaptation is valuable when a reading can move success
probability across the commitment threshold. This test measures the
value of both local and bulk information in the reading. With an
exact redraw baseline, the oracle matched-score gap also bounds
fixed-probe regret on the restored continuation
(Eq.~\eqref{eq:matched-commit-regret}).

\paragraph{Single-contact supervision leaves persistent belief unresolved.}
New sites have fresh local fields and share bulk mechanics. Keeping
the posterior with a simulator-supervised mechanics prior improves
episode reward. With the joint model's learned slots, carry and
reset usually agree and the reward difference is inconclusive.

Before contacts one and four, mean carry entropy is $2.692$ and
$2.670$ nats, respectively. A uniform belief over the same slots has $2.773$
nats of entropy (Figure~\ref{fig:gpu-control}b and
Table~\ref{tab:gpu-stage2-control}). The fitted slots respond weakly
to feedback and produce little change in decisions. Single-contact
forecasts can agree even when their bulk posteriors differ.
When the first contact predicts a later outcome and the retained
state is the only path between contacts, a history-blind model
pays strictly positive prediction error
(Appendix~\ref{app:persistent-identification}). The two carry--reset
effects are measured within their respective models and holdouts.

\subsection{What the planner adds}
\label{sec:planning-ablations}

Calibrating reading and success probabilities improves the learned
reward-only policy while holding its action objective fixed. An
exact one-contact reward planner already values choosing the
terminal action after seeing the reading. The Lean-checked reward
bound for a positive target-information bonus follows from comparing
the action that maximizes reward with the action selected by the
bonus (Appendix~\ref{app:efe-derivation}). In the learned models the
registered bonus contrast is inconclusive and below the practical
threshold. A small calibrated, spending-matched gain on standard
blocks is inconclusive under field transfer
(Table~\ref{tab:gpu-decisions}). The 2D nuisance ablation illustrates
why the choice of information target matters
(Figure~\ref{fig:policy}).

For repeated contacts with the supervised prior, greedy already
probes on most first contacts for current reward and learns from the
resulting feedback. Lookahead has an uncertain reward advantage and
a substantially longer CPU latency tail. The finite backup describes
optimal planning under the specified model, including settings where
an early probe pays off only later
(Appendix~\ref{app:belief-theory}). Our measured comparison concerns
this task and its fitted likelihoods.

\section{Discussion}
\label{sec:discussion}

SWAP supplies a physical control for evaluating counterfactual
updates. A model that detects local evidence can still overcommit
to it, even with a population loss that identifies the correct
update. The fresh comparisons show where calibration helped.
Observation likelihood and geometry gating improved scores relative
to their controls, with positive absolute recovery on fresh
short-wide blocks for the gated model and poor absolute recovery
under the short-field shift.

The belief comparison reveals a different gap. A single-contact
forecast can use a latent variable without learning a persistent
state that is updated by feedback at later contacts. Testing
posterior motion and carry versus reset makes this property
observable. The forecasting objective and the control benchmark
therefore probe different aspects of a learned world model.

\paragraph{Limitations and future work.}
Our experiments concern simulated blocks and a fixed restored
target action. A crossed two-action, two-field design can test
whether local evidence changes action ranking. Multi-contact
supervision could train the posterior inferred at one contact to
predict a later reading and outcome under the same bulk mechanics.
A reading-supervised video head would test the readout bottleneck
with live decisions. The current simulator ablations support
locality and adaptation within the settings tested
(Appendix~\ref{app:original}).

\section*{Impact Statement}
Paired simulation can expose forecast errors near contact transitions before a world model is used in control. Model performance in this benchmark should be checked on the intended equipment, sensing, and contact conditions before safety-critical use.

\section*{AI Disclosure Statement}
Generative AI assistants were used for research planning, literature synthesis, software and proof development, result analysis, and substantial drafting. The ManiSkill archive records pilot revisions and the frozen analysis settings. The later Genesis supporting ablation was recorded after it ran. Lean and an axiom audit independently check the explicitly identified formalized claims.

\bibliographystyle{icml2027}
\bibliography{references}

\appendix
\onecolumn
\raggedbottom
\section{Evidence and evaluation protocol}
\label{app:protocol}

Table~\ref{tab:gpu-main} collects the principal comparisons. The
following subsections give the cohort and control details needed to
interpret each result. Stage~2 fresh groups are the primary test of
joint training. Scoring the frozen fits on the earlier groups is a
retrospective check.

\WorkstationMainTable
\input{sections/study_a6000.tex}

\FloatBarrier
\section{Supporting ablations in Genesis and ContactField}
\label{app:original}

\paragraph{Genesis tests physical locality.}
The original Genesis seeds compare intact pairs to targets shuffled
within the visible root and bulk mechanism. Pairing improves the
shared-test forecast at the long scale in both seeds.
The exploratory physical replay uses independently redrawn fields
and matched objects at two probe offsets. The pairing gain weakens
with a target redraw or a farther probe. The effect survives
constrained sliding and a refitted force-pulse target. These
alterations isolate locality across changes to motion and force law.
The later Genesis experiments were recorded after the runs. Their
effect sizes and intervals describe that exploratory cohort.

\paragraph{ContactField tests the update and control distinctions.}
In the frozen sequence study, shared training improves Brier relative
to independent training, while the recurrent matched score remains
uncertain. On a separate action pair, the signed slip contrast reverses
for advance and brake. Validation scaling helps advance. The actual
post-touch experiment compares deciding before and after a matched
fixed drag. It verifies the adaptation contrast under different
simulated dynamics. The detailed protocols, frozen estimates, and
earlier planning experiments remain in the benchmark archive.

\begin{table}[H]
\centering
\small
\caption{Supporting contrasts from the archived simulators. Brackets give
pointwise object or object/material group bootstrap intervals. The first
two rows compare Brier reductions over the same-mechanism shuffle.
The advance and braking rows use the signed slip covariance with
the observed paired target difference.}
\label{tab:supporting}
\begin{tabular}{@{}llc@{}}
\toprule
Simulator & Contrast & Estimate [interval] \\
\midrule
Genesis & Near shared minus near redrawn, pairing gain & \NullContrast \\
Genesis & Near minus far, pairing gain & \OffsetContrast \\
Genesis & Force pulse, matched score & \PulseObs \\
ContactField & Shared minus redrawn recurrent training, Brier reduction & $.0112\;[.0085,.0140]$ \\
ContactField & Recurrent matched score & $.0010\;[-.0012,.0031]$ \\
ContactField & Slip covariance, advance & $.0255\;[.0197,.0313]$ \\
ContactField & Slip covariance, braking & $-.0276\;[-.0347,-.0202]$ \\
ContactField & Fixed drag, adaptation minus precommit reward & \ContactFieldAdaptation \\
\bottomrule
\end{tabular}
\end{table}

\paragraph{Target-directed information and nuisance probes.}
In the 2D fixture a nuisance probe reveals a state feature independent
of the target and leaves gross decision value unchanged. A full-state
information term can pay for that probe at a high enough weight.
The target-directed term $I_{\rm cf}=I(X;B\mid R,a)$ is zero in this
case. The resulting policies and net rewards illustrate the
nuisance-probe guarantee in Appendix~\ref{app:efe-derivation}.

\begin{figure}[H]
\centering
\includegraphics[width=.85\linewidth]{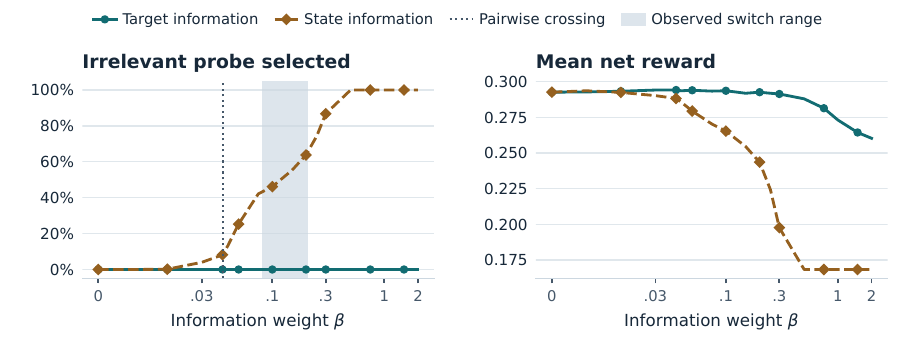}
\caption{Supporting 2D nuisance-probe ablation. With greater information
weight, the full-state objective begins to select an irrelevant probe
and loses reward. The target-directed objective assigns that reading
zero information. The vertical line marks the theoretical pairwise
crossing, and shading shows the range of observed selection switches.}
\label{fig:policy}
\end{figure}

\section{Additional audited identities}
\label{app:identities}

The following results explain what the paired test identifies, how
its controls remove local dependence, and why an update size chosen
on one domain can fail after transfer.

\subsection{What supervision leaves undetermined}

Separate action marginals leave the conditional law undetermined, as $(U,U)$ and $(U,-U)$ demonstrate for a fair sign $U$. Even matching an unconditional contrast leaves a sharp ambiguity.

\begin{proposition}[Marginals and a contrast can leave $1/6$ excess Brier]
\label{prop:marginals}
There exist two laws with the same laws of $X$, $Y$, and $Y-X$, for which the minimax excess Brier of forecasting $\mathbf{1}\{Y=1\}$ after $X$ from those three laws alone is $1/6$.
\end{proposition}

\begin{proof}
Let $X$ be uniform on $\{0,1,2\}$. In one world, the values of $Y$ in that order are $(1,0,2)$ and in the other they are $(0,2,1)$. Both marginals are uniform and $Y-X$ is uniform on $\{-1,0,1\}$ in both. The event agrees at $X=1$ and disagrees at $0$ and $2$. At each disagreement the average squared error across the worlds for prediction $q$ is $(q-1/2)^2+1/4$. The larger loss is at least the mean, which is at least $2(1/3)(1/4)=1/6$. Predict $1/2$ at the two disagreements and zero elsewhere to attain this loss in both worlds. The oracles have zero loss.
\end{proof}

\subsection{What a finite shuffle removes}

\begin{corollary}[Attenuation from fixed points]
\label{prop:shuffle}
Draw $m$ iid paired outcomes per $(r,w)$ cell and permute the targets uniformly and independently of the data. For a row averaged over the draws and permutation, the shuffled law is $P_\lambda=\lambda P+(1-\lambda)Q$ with $\lambda=1/m$. Its clean-test excess oracle Brier is $(1-\lambda)^2 G(r)$.
\end{corollary}

\begin{proof}
The target remains with its original row with probability $1/m$. On other matches the target came from a distinct iid field draw at the same mechanism, giving \eqref{eq:independent}. Both mixture components have the same marginal of $(R,X)$, so their posterior weights are $\lambda$ and $1-\lambda$ after observing $X$. Substituting $p_\lambda=\lambda p_P+(1-\lambda)p_Q$ into \eqref{eq:gain} gives the result.
\end{proof}

Even a uniform shuffle leaves some local dependence when a cell has few draws. The exact attenuation describes the population row law. Sampling, optimization, and approximation can change the learned gap, and shuffled rows can remain dependent.

\subsection{A spatial prediction under Gaussian thresholding}
\label{sec:spatial}

For binary $X$ within a fixed mechanism cell with $q=\prob(X=1)\in(0,1)$, $\E[B\mid X]-\E[B]$ is a linear function of $X$. Its variance is
\begin{equation}
 G_{\rm cell}=\frac{\Cov(X,B)^2}{q(1-q)}.
 \label{eq:binarycov}
\end{equation}
Consider the special case $X=\mathbf{1}\{U_0>0\}$ and $B=\mathbf{1}\{U_1>0\}$ for standardized Gaussian field values with correlation $\rho(d)=\exp[-d^2/(2\ell^2)]$. With an isotropic pair of standard Gaussians, the angular intersection of the two positive half-planes has width $\pi-\arccos\rho$. This gives $\Cov(X,B)=\arcsin(\rho)/(2\pi)$ and
\begin{equation}
 G_{\rm cell}(d,\ell)=\frac{\arcsin^2\!\left(e^{-d^2/(2\ell^2)}\right)}{\pi^2}.
 \label{eq:spatial}
\end{equation}
The proxy predicts decay with $d/\ell$. In ManiSkill, the support pads average over footprints and sample new field locations as the block moves. A commanded centre offset is therefore an intervention on probe placement, with effective spacing between sampled regions depending on the footprint and motion.

\paragraph{Marginal flow.}
Under independent-base linear interpolation between two standard normals, $x_t=(1-t)x_0+tx_1$. Regression of velocity $x_1-x_0$ on $x_t$ produces $v(t,x)=(2t-1)x/[(1-t)^2+t^2]$ \citep{lipman2023}. The endpoint transport is the identity, so coupling two such marginals by a shared base realizes identical outcomes. At true correlation $-0.8$, that prediction has MSE $3.60$, compared with $0.36$ for the conditional mean and $0.72$ for an independent draw from the true conditional law. For continuous pairs, subtraction is 1-Lipschitz for the sum ground metric, so the Wasserstein-1 distance of unconditional contrasts is bounded by that of their joint laws.

\paragraph{Information data processing.}
For hidden $H$ and outcomes $(X,B)$ conditionally independent given $H$, the chain rule gives $I(B;H,X)=I(B;H)$, and reversing the expansion gives $I(B;H,X)=I(B;X)+I(B;H\mid X)$. Nonnegativity of conditional mutual information yields $I(B;X)\le I(B;H)$.

\subsection{Update scaling and contact modes}
\label{app:update}

Fix $r$ and an update direction $h=f-g$ fitted before test. Write $A=\E[h^2\mid r]$
and $C=\E[h\delta\mid r]$. Replacing $f$ by the interpolation $g+\lambda h$
for $0\leq\lambda\leq 1$ preserves valid probabilities. Its matched score is
$2\lambda C-\lambda^2 A$. For $A>0$, completing the square gives
$C^2/A-A(\lambda-C/A)^2$. The best scale in this interval is $C/A$ clipped
to $[0,1]$. Some positive scale gives a positive score exactly when $C>0$.
Both terms can be estimated on matched validation draws and the chosen
scale frozen for testing. On a transfer cohort a frozen
$\lambda_{\mathrm{src}}>0$ yields negative score if
$C_{\mathrm{tgt}}<\lambda_{\mathrm{src}}A_{\mathrm{tgt}}/2$. The target
alignment then fails to cover the squared size of the scaled update.
Figure~\ref{fig:gpu-recovery}(b) shows the estimates and their uncertainty.

The observation can also update a distribution over contact modes. Replace
$B_A,B_B$ by one-hot vectors over a common finite set of modes, and let $h$ be
the difference of their forecast probability vectors. If $\boldsymbol\delta$
is the conditional mean of $B_A-B_B$ given the factual reading and $r$,
the expected score $2h^\top(B_A-B_B)-\|h\|_2^2$ equals
$\E[\|\boldsymbol\delta\|_2^2\mid r]-\E[\|h-\boldsymbol\delta\|_2^2\mid r]$.
Lean checks the one-hot identity by summing the binary coordinate
identities. Squared Euclidean loss is the multiclass Brier score, which
extends the measurement to shifts among sticking, sliding and tipping.

\paragraph{Square-integrable targets.}
Propositions~\ref{prop:projection} and~\ref{prop:lower} and the
nested sensing identity also hold for real-valued targets with
finite second moment and squared-error loss. The redraw preserves
the target marginal, so both target labels are square-integrable
if either is. The paired difference still has conditional mean
$\delta$, and orthogonal projection onto the smaller reading
space gives the sensing identity. The same score can therefore
evaluate real outcomes such as displacement or force.

\paragraph{When residual reuse helps.}
At a fixed context with exact marginal means $\mu_0,\mu_1$, unit residual
reuse predicts $\mu_1+(Y_0-\mu_0)$. Its mean squared error is
$\Var(Y_1-Y_0)$, since its error is the centered action contrast. This is
half the expected squared contrast difference across independent draws of the
hidden factors. For centered $U$, the smooth responses $Y_0=U$ and
$Y_1=kU$ give error $(k-1)^2\Var(U)$. Thus contact transitions are one
source of error, and distinct sensitivities to the same field can also
vary the action contrast. This finite identity in the companion audit
provides a diagnostic for the residual-reuse baseline and specializes the
action--disturbance interaction studied by \citet{balestriero2026}.

\subsection{Finite-fit bias and variance}
\label{app:finite-fits}

Fix $R=r$. Let $H_n(x)$ be the update from a random training set
and fitting procedure, with this randomness independent of the
holdout. Write $\mu_n(x)=\E_{\rm fit}[H_n(x)]$ and
$V_n(r)=\E_X[\Var_{\rm fit}(H_n(X))\mid r]$. The variance averages
over readings at fixed context.

\begin{proposition}[Bias and variance of the matched score]
\label{prop:bias-variance}
For square-integrable fits,
\begin{align}
 \E_{\rm fit,test}[S_{H_n}\mid r]
 &=G(r)-\E[(\mu_n(X)-\delta(R,X))^2\mid r]-V_n(r).
 \label{eq:matched-bias-variance}
\end{align}
If $V_n(r)>G(r)$, the expected score is negative, including when
the estimator is unbiased at every supported reading.
\end{proposition}

\begin{proof}
For each frozen fit, Proposition~\ref{prop:lower} gives its expected
score on the same test law. At each reading write the error as
$(H_n-\mu_n)+(\mu_n-\delta)$. The mixed term averages to zero over
training randomness. Averaging the squared bias and variance over
the reading law gives Eq.~\eqref{eq:matched-bias-variance}.
\end{proof}

For twin heads the fit variance of their difference is
$\Var_{\rm fit}(\hat p_P)+\Var_{\rm fit}(\hat p_Q)
-2\Cov_{\rm fit}(\hat p_P,\hat p_Q)$ at each reading. Shared data
or parameters can make the covariance substantial. If the update
is pointwise unbiased, $\E_{\rm fit,test}[H_n\delta\mid r]=G(r)$
and $\E_{\rm fit,test}[H_n^2\mid r]=G(r)+V_n(r)$. For a common
scale $s$ at this context the expected score is then
$2sG(r)-s^2[G(r)+V_n(r)]$. When $V_n(r)>0$ its unique maximizer
is $s^*=G(r)/(G(r)+V_n(r))<1$. For biased fits the alignment
and magnitude formula in Appendix~\ref{app:update} applies.
This result gives a mechanism for overshoot at small signal
strength. The held-out score by itself does not apportion the
measured error between bias and variance.

\subsection{Persistent state and prediction across contacts}
\label{app:persistent-identification}

\begin{proposition}[When a trivial bulk representation can match both forecasts]
\label{prop:trivial-bulk}
At fixed context, if $\Pi(w\mid x)=\pi(w)$ on supported readings,
then $p_Q(x)$ equals the pre-touch target mean for every supported
$x$. Conversely, let a factorized model have a redraw forecast
constant over its own reading support. It has an equivalent model
with a single bulk state that preserves its reading law and both
forecasts on that support.
\end{proposition}

\begin{proof}
The redraw forecast averages the bulk-specific target means
$\bar b(w)$ under $\Pi(w\mid x)$. If that posterior equals the
prior, the average is constant. For the converse put $(w,u)$
into one new local slot with prior $\pi(w)m(u\mid w)$ and keep
its original reading likelihood and decoder. Its factual joint
law over the reading and target is preserved, so the shared forecast
is unchanged. Redrawing the whole slot gives the pre-touch mean.
By marginal preservation this mean is the original constant
redraw forecast. The new bulk posterior is a point mass both
before and after every supported reading.
\end{proof}

For example, take independent fair bits $W,U$, a reading
$X=(W,U)$, and shared target $B_A=U$. The original reading reveals
$W$ and the redraw forecast is always one half. The one-bulk model
matches both forecasts, including the nonzero local update. Thus
even exact forecasts need not determine whether the inferred bulk
state moves. A varying redraw forecast rules out a trivial bulk
posterior in this architecture, while still allowing different
nontrivial latent parameterizations.

\paragraph{What a second contact adds.}
Fix both visible contexts $r_1,r_2$. Suppose the persistent
posterior is the only route from the first reading $X_1$ to the
second forecast, with the new local field drawn afresh given the
bulk. Write $p_2(x)=\prob(B_2=1\mid r_1,r_2,X_1=x)$.
A predictor that is blind to $X_1$ uses one target probability $c$.
Its excess Brier risk is $\E[(p_2(X_1)-c)^2\mid r_1,r_2]$, whose
minimum is $\Var(p_2(X_1)\mid r_1,r_2)$. For a binary target,
$I(B_2;X_1\mid r_1,r_2)>0$ means that the conditional success
probability differs from its reading-averaged value on a set of
positive probability. The variance and the excess risk are then
strictly positive. The same implication holds for vector Brier
risk on the joint outcome $(X_2,B_2)$ because a varying target
marginal requires at least one varying joint probability. Lean
checks the finite implication from positive binary target information
to strictly positive joint excess risk. The result requires
predictive history to reach the second forecast and leaves the
latent parameterization undetermined.

\subsection{What the observation likelihood constrains}
\label{app:reading-likelihood}

At fixed $r,w,x$, Bayes' rule uses local likelihood ratios.
A common multiplier of $q(x\mid w,u)$ across $u$ cancels.
Holding the local prior fixed and raising fixed-reading
likelihoods to power $\tau$ multiplies the log likelihood ratio
between slots by $\tau$. Among slots of positive prior mass,
a unique likelihood maximizer receives all the limiting
posterior mass as $\tau\to\infty$. Lean checks the limit along
integer exponents. This is a comparison of
posterior weights at one reading. The target update still depends
on the decoder. For instance, under a uniform prior on three
slots, take decoder values $(1/2,1,0)$ and likelihoods
$(3/4,1/2,1/4)$ at the given reading. The posterior mean
moves away from the prior mean at unit temperature and returns
to it in the hard limit.

The expected marginal reading negative log likelihood at fixed
$r$ is $H(P_X)+D_{\rm KL}(P_X\Vert q_\theta^X)$, where $q_\theta^X$
integrates the likelihood over both slots. The term therefore
constrains the marginal reading law. A binary example shows its
limit. Let $U$ be fair, and let $X=U$ with probability $a$ and
$X\ne U$ otherwise. The marginal of $X$ is fair at every
$a\in[0,1]$, while $\prob(U=X\mid X)=a$. The same optimal marginal
likelihood supports either a uniform or a deterministic local
posterior. The score improvement with the observation term in
Section~\ref{sec:results} is consequently a property of the fitted
model and data. The marginal loss alone supplies no guarantee on
posterior entropy or update size.

\section{Derivations of the planning strategies}
\label{app:strategies}

The live-control comparisons hold the feedback law fixed within each
model. These derivations state what each objective optimizes under
that law and which guarantees depend on an exact likelihood.

At a fixed visible context and observed history, the planner chooses an
opening action $a$. The post-touch menu consists of skip, drag, and press.
Write $X$ for its reading
and $B_a$ for success of the target push from the state left by $a$. For
each candidate, the model gives a likelihood $\ell_a(x)$ and a success
forecast $p_a(x)$ conditional on the reading. Together these define the
joint law $q_a(x,1)=\ell_a(x)p_a(x)$ and
$q_a(x,0)=\ell_a(x)(1-p_a(x))$. Skip has zero cost and one uninformative
reading. Equation~\eqref{eq:independent} in the main text instead controls
the local field for a target at the restored root.

Table~\ref{tab:planner-map} locates the policies by their information set
and optimization rule. A hat indicates that the law or payoff used in
the score is fitted. Net reward is computed from the selected physical
branch, with the same probe cost in the prediction and in the outcome
score. Only the selected action's observations enter the next decision.

\begin{table}[H]
\centering
\small
\caption{Strategies in the simulations and the derivations relating their objectives.
Prediction-time information is restricted to visible context, learned
forecasts, and feedback already received.}
\label{tab:planner-map}
\begin{tabular}{@{}p{.205\linewidth}p{.43\linewidth}p{.30\linewidth}@{}}
\toprule
Strategy & Opening action or policy value & What can change after the reading? \\
\midrule
Skip / precommit &
Skip value or expected payoff from a decision chosen in advance
(Eq.~\eqref{eq:single-contact-values}) & The terminal decision is fixed. \\
Greedy Bayesian &
Maximize expected immediate reward after observation and cost
(Eqs.~\eqref{eq:single-contact-values}, \eqref{eq:typed-greedy}) &
Commit if the posterior success probability exceeds one half. \\
Information bonus &
Immediate value plus weighted target, state, or parameter information
(Eqs.~\eqref{eq:reward-efe}, \eqref{eq:type-bonus}) &
The basic bonus changes the opening choice. The terminal reward rule stays the same. \\
Calibrated selection &
Recompute values under calibrated probabilities and add a fitted payoff correction.
The gated arm also weights the bonus (Eq.~\eqref{eq:gated-score}). &
The calibrated conditional forecast determines commitment. \\
Two-touch control &
Choose stop or a second probe before or after the first reading
(Eq.~\eqref{eq:two-touch-comparison}). &
A contingent policy can change the second probe. \\
Belief lookahead &
Maximize the current payoff plus future payoff by backing up posterior
branches (Eq.~\eqref{eq:belief-backup}). &
Reading and outcome feedback change later choices. \\
Adaptive contact model &
Update both friction and structure.
The entropy-bonus variant values observed structure feedback
(Eq.~\eqref{eq:structure-entropy-branches}). &
Commitment reveals the outcome and may help distinguish the models. \\
\bottomrule
\end{tabular}
\end{table}

\subsection{Post-touch decision value and Bayesian greedy}
\label{app:decision}

If $d(x)\in\{0,1\}$ indicates commitment, the realized reward is
$d(x)(2B_a-1)-c(a)$. Its conditional expectation before paying the probe
cost is $d(x)(2p_a(x)-1)$. Maximizing over the two decisions gives
$\phi(p)=\max(2p-1,0)$ and the implemented rule $d(x)=\mathbf{1}\{p_a(x)>1/2\}$.
For $\bar p_a=\sum_x\ell_a(x)p_a(x)$, the two opening values are
\begin{align}
 J_{\rm ad}(a)&=\sum_x\ell_a(x)\,\phi(p_a(x))-c(a),\nonumber\\
 J_{\rm pre}(a)&=\phi(\bar p_a)-c(a).
 \label{eq:single-contact-values}
\end{align}
The first expression chooses the terminal action after seeing $x$.
The second averages the success probability before choosing. Maximizing
$J_{\rm ad}$ is greedy Bayesian control for one contact. Maximizing
$J_{\rm pre}$ selects a probe and a precommitment rule together. The
fixed-drag comparison evaluates both expressions at the same probe.

For a general finite set of terminal decisions, let $u_a(x,d)$ be
expected terminal utility after probe $a$. Then
$V_{\rm ad}=\E[\max_d u_a(X,d)]$ and
$V_{\rm pre}=\max_d\E[u_a(X,d)]$. Every precommitted policy is an available
adaptive policy. Lean checks that an observation-wise maximizer attains
$V_{\rm ad}$, and that the improvement over skipping decomposes as
\[
 V_{\rm ad}-c(a)-V_{\rm skip}
 =\underbrace{(V_{\rm ad}-V_{\rm pre})}_{\text{value of using the reading}}
 +\underbrace{(V_{\rm pre}-V_{\rm skip})}_{\text{change in physical continuation}}-c(a).
\]
This is why the fixed-probe comparison isolates adaptation and the
precommit-minus-skip comparison also includes the physical change.

For commit or abstain, $V_{\rm ad}=\E[V(p_a(X))]$ and $V_{\rm pre}=V(\E p_a(X))$. Set $\bar p=\E p_a(X)$. Write $V(p)=p-1/2+|p-1/2|$ and cancel the linear terms. Jensen's inequality gives $\Delta_a\geq 0$, with equality when the supported posteriors all lie on one weak side of $1/2$. For the converse, if $\bar p\geq 1/2$ then $\Delta_a=2\E[(1/2-p_a(X))_+]$, whose vanishing forces $p_a(X)\geq 1/2$ on the support. If $\bar p\leq 1/2$, use $\Delta_a=2\E[(p_a(X)-1/2)_+]$. For binary Brier loss $(B-q)^2$, the conditional excess risk of forecast $\bar p$ versus $p_a(X)$ is $(p_a(X)-\bar p)^2$. The reverse triangle inequality and Cauchy--Schwarz give
\[
0\leq \Delta_a \leq \E|p_a(X)-\bar p|
     \leq \sqrt{\E[(p_a(X)-\bar p)^2]}.
\]
The equiprobable pair $1/2\pm d$, $0\le d\le 1/2$, attains equality with $\Delta_a=d$. For two laws with the same observation law and prior success probability, the prior terms in the absolute-value identity cancel. The same inequalities bound the absolute difference in the two sample values by the root mean squared difference in their posteriors.

\subsection{Expected free energy in reward units}
\label{app:efe-derivation}

Variational free energy for a realized observation $o$ and a belief $q(s)$
is $\E_q[\log q(S)-\log p(S,o)]$. Factoring the joint into the evidence
and the posterior gives
\[
 F(q;o)=D_{\rm KL}\big(q(S)\,\|\,p(S\mid o)\big)-\log p(o).
\]
With positive evidence the exact posterior minimizes this expression.
The contact planner uses finite Bayesian updates for its persistent latent
variables and uses learned binary likelihoods in those updates.

Expected free energy scores a proposed action using a predictive joint
$q_a(s,o)$. For a preferred outcome distribution $P_\star(o)$,
one conventional risk-plus-ambiguity form is
\begin{align}
 G_{\rm std}(a)
 &=D_{\rm KL}\big(q_a(O)\,\|\,P_\star(O)\big)
     +\sum_s q_a(s) H(q_a(O\mid s))\nonumber\\
 &=\E_{q_a}[-\log P_\star(O)]-I_{q_a}(S;O).
 \label{eq:standard-efe}
\end{align}
The KL term equals the cross-entropy minus $H(q_a(O))$. Adding
conditional entropy leaves the negative mutual information
\citep{sajid2021design}. For the contact score, let terminal outcome $Z$
have utility $u(Z)$, with Gibbs preference
$P_\star(z)=\exp(u(z)/\tau)/Z_\star$ on the same support for all candidates.
Then $\E[-\log P_\star(Z)]=-\E[u(Z)]/\tau+\log Z_\star$.
Choose a separate predictive information channel $I_a$ on the probe
reading and weight it in dimensionless units by $\beta/\tau$.
Multiplying the resulting score by $\tau$ and dropping the common
$\tau\log Z_\star$ gives the implementation
\begin{equation}
 G(a)=c(a)-V_{\rm ad}(a)-\beta I_a=-J_{\rm ad}(a)-\beta I_a .
 \label{eq:reward-efe}
\end{equation}
Here $\beta$ measures reward per nat. This is the reward-unit objective
used by the probe selectors. Equation~\eqref{eq:standard-efe} refers to a
single joint for preferences and information. In
Eq.~\eqref{eq:reward-efe}, preferences apply to the terminal payoff and
the information bonus is computed for the specified latent or target and
the probe reading. Lean checks the Gibbs conversion.

The target-information bonus uses
\[
 I_a=I_{\rm cf}(a)=I_{q_a}(X;B_a)
    =h(\bar p_a)-\sum_x \ell_a(x)h(p_a(x)),\qquad
 h(p)=-p\log p-(1-p)\log(1-p).
\]
This follows by subtracting the conditional entropy of $B_a$ from its
marginal entropy. The original 2D fixture uses the same scoring rule
with the target at the restored root. Its state-information comparison
uses $I(S;X)$. Its deterministic sensors have
$H(X\mid S)=0$ and thus contribute $H(X)$. An independent noise sensor
contributes zero. A probe about a nuisance variable can have
$I(S;X)>0$ and $I(B;X)=0$. When it leaves gross reward unchanged, a
state bonus favors it over skip once $\beta I(S;X)>c(a)$. The
target-focused score charges it exactly its cost in that case.

\paragraph{What the bonus can change.}
For the same candidate actions at a single contact, write $J(a)$
for exact adaptive net reward, $a_0$ for a maximizer of $J$, and
$a_\beta$ for a maximizer of $J+\beta I$. Lean checks
\begin{equation}
0\leq J(a_0)-J(a_\beta)\leq \beta[I(a_\beta)-I(a_0)].
\label{eq:exact-bonus-regret}
\end{equation}
The optimality of $a_0$ gives the lower bound. The penalized objective
at $a_\beta$ is at least its value at $a_0$, giving the upper bound by
rearrangement. The value $J$ already allows the action after the
reading to depend on that reading.
If the planner maximizes $\hat J+\beta I$ with $|\hat J-J|\leq\epsilon$ uniformly, $0\leq I\leq C$, and $\beta\geq 0$, the gap to the exact oracle is at most $2\epsilon+\beta C$. One adds and subtracts the two estimates and uses the estimated objective inequality. For a target-independent probe the target bonus vanishes, so its score minus the skip score is $c(a)-(V_{\rm ad}-V_{\rm skip})$. The gap equals the cost when the continuation value agrees with skipping.

For the costly informative example, a fair $X$ yields success posteriors $.7$ and $.9$. Both probe continuations commit, as does the skip continuation with success probability $.8$. The gross value is $.6$ in all cases. The oracle Brier gain of observing $X$ is $.01$. The target mutual information is
\[
 I(X;B)=\tfrac7{20}\log\tfrac78+\tfrac3{20}\log\tfrac32
       +\tfrac9{20}\log\tfrac98+\tfrac1{20}\log\tfrac12
       \in (.03242,.03244).
\]
Lean checks the enclosure with finite logarithm sums and a remainder bound. At probe cost $.01$ and $\beta=.5$, the increase in the bonus exceeds the cost, while the net reward falls by $.01$.

\subsection{Calibrated probabilities, values, and spending controls}
\label{app:probe-followup-theory}

\paragraph{Calibrate the action advantage.}
Fix the fitted terminal rule $d_a(X)\in\{0,1\}$ and write
$Y_a=d_a(X)(2B_a-1)-c(a)$ for its realized net reward. At a root, let
$Q_a=\E[Y_a\mid R]$. For a forecast $g_a$ fixed on that root,
\[
 \E[(Y_a-g_a)^2\mid R]
 =\E[(Y_a-Q_a)^2\mid R]+(g_a-Q_a)^2 .
\]
Thus a squared-loss correction trained on disjoint roots can target the value
of a frozen rule. For the common skip action $0$, the regression target is
$(Y_a-Y_0)-(\hat Q_a-\hat Q_0)$. Averaging gives the error of the fitted
advantage. A uniform value error of $\epsilon$ bounds greedy selection regret by
$2\epsilon$. Directly bounding an advantage error by $\epsilon$ makes an
estimated advantage above $\epsilon$ sufficient for positive true advantage.
The simulation supplies all candidate outcomes at each root.
For the spending-matched control, select $a_\eta$ by maximizing
$\hat J_a+\eta c(a)$ at zero bonus. The costs of the selected actions
increase weakly with $\eta$. Adding the optimality inequalities at
$\eta_1\le\eta_2$ gives
$(\eta_2-\eta_1)[c(a_{\eta_2})-c(a_{\eta_1})]\ge0$.
Let two such policies spend $c_\ell<c_h$ on validation. Using the
higher-spend policy with weight $(c-c_\ell)/(c_h-c_\ell)$ attains the
bracketed target spend $c$ in expectation. The weight is fixed before
the test, where both policies pay the original probe costs.

\paragraph{How the fitted correction enters the score.}
The calibration stage first adjusts a raw Bernoulli probability $\hat p$
on its logit scale. For development features $z_i$ (including an intercept
and, for the outcome head, the reading) and outcomes $y_i$, it fits
\[
 w^\star=\arg\min_w\left\{\frac{1}{n}\sum_{i=1}^n
 [\log(1+\exp(l_i))-y_i l_i]+\frac{\rho}{2}\|w\|^2\right\},
 \qquad l_i=\operatorname{logit}(\hat p_i)+z_i^\top w .
\]
This is Bernoulli negative log likelihood plus ridge regularization.
The deployed probability is
$\sigma(\operatorname{logit}(\hat p)+\alpha z^\top w^\star)$ with $\alpha$
chosen on validation. We calibrate reading likelihoods and conditional
success probabilities and recompute $J_{\rm ad}$ and $I(X;B_a)$ using
the resulting joint.

For reward calibration, let $Y_a=d_a(X)(2B_a-1)-c(a)$ be the payoff of
the frozen terminal rule. For skip $0$, the regression target
$Y_a-Y_0-(\hat J_a-\hat J_0)$ has expectation equal to the error of the
predicted advantage. Thus ridge regression on visible context and
predicted advantages estimates a correction $\widehat e_a$, with
$\widehat e_0=0$. The validation chooses the correction scale $\lambda$.
For a binary reading the implemented gated score is
\begin{align}
 g_a &= \mathbf{1}\{\min_x\hat p_a(x)<1/2<\max_x\hat p_a(x)\}
                  \,4\ell_a(1)\big(1-\ell_a(1)\big), \nonumber\\
 J^{\rm gate}(a)&=\hat J_a+\lambda\widehat e_a+\beta g_a I_a.
 \label{eq:gated-score}
\end{align}
The threshold test follows the decision-value result above. The extra
factor downweights a reading that is unlikely to vary because
$4\ell_a(1)(1-\ell_a(1))$ vanishes at either deterministic endpoint and
peaks at a balanced reading. This factor is a fitted planning heuristic.
The fixed-bonus arm uses $g_a=1$ and the zero-bonus arm sets $\beta=0$.

\subsection{A second probe within the same contact}
\label{app:two-touch}

After first probe $a$ and reading $x$, define the gross value of stopping
the probing sequence as $s_a(x)=\phi(p_a(x))$. For a second probe $j$,
let $\ell_{a,j}(y\mid x)$ be its reading likelihood, and let
$p_{a,j}(x,y)$ forecast the outcome from the actual state after both
probes. Its continuation value is
\[
 q_{a,j}(x)=\sum_y\ell_{a,j}(y\mid x)\phi(p_{a,j}(x,y))-c(j).
\]
The menu includes stopping, with $q_{a,\rm stop}(x)=s_a(x)$. The first
probe is charged in both policies below. They differ in the position
of the maximization over the second probe.
\begin{align}
 J_{\rm contingent}(a)&=-c(a)+\sum_x\ell_a(x)\max_j q_{a,j}(x),\nonumber\\
 J_{\rm fixed}(a)&=-c(a)+\max_j\sum_x\ell_a(x)q_{a,j}(x).
 \label{eq:two-touch-comparison}
\end{align}
The contingent policy takes the best branch after seeing $x$. The
fixed-sequence control chooses its second probe in advance and still
conditions the terminal commitment on the available readings. Both
opening-action menus include skip. For a fixed first action the
contingent value dominates each preselected option, including stop,
by comparing pointwise before taking the expectation. The benefit
over stop is strict as soon as a better second probe exists on a
positive-probability reading. Lean checks the maximum, the
dominance, and its stability under errors in branch values.

\subsection{Repeated contacts and Bayesian greedy}
\label{app:bayes-greedy}

Let $\theta$ be a persistent bulk-friction class, with current belief
$\pi(\theta)$, and let $L_t(x,b\mid a,\theta)$ be the fitted joint
likelihood at the announced contact $t$. Define the unconditional
branch weights
$\mu_{a x b}=\sum_\theta\pi(\theta)L_t(x,b\mid a,\theta)$ and
$\mu_{a x}=\mu_{a x 0}+\mu_{a x 1}$. On a branch with
$\mu_{a x}>0$, setting $p_a(x)=\mu_{a x1}/\mu_{a x}$ in
Eq.~\eqref{eq:single-contact-values} cancels the normalization:
\begin{equation}
 J_t(a,\pi)=-c(a)+\sum_x[\mu_{a x1}-\mu_{a x0}]_+,
 \qquad [u]_+=\max(u,0).
 \label{eq:typed-greedy}
\end{equation}
A zero-mass reading contributes zero. The Bayesian greedy rule chooses
the largest $J_t$. After observing $x$, it updates to
$\pi_x(\theta)=\pi(\theta)\sum_b L_t(x,b\mid a,\theta)/\mu_{ax}$.
If it commits and sees $b$, it updates further to
$\pi_{x,b}(\theta)=\pi(\theta)L_t(x,b\mid a,\theta)/\mu_{a x b}$.
Abstention carries forward $\pi_x$. The next contact uses this updated
belief. Lean checks normalization and the identity that averaging
posteriors over possible feedback recovers the prior.

The friction-information heuristic weights the information in the
probe reading by the remaining horizon:
\begin{equation}
 a_t^\star\in\arg\max_a
 \left\{J_t(a,\pi)+\beta\frac{T-t}{\max(1,T-1)}
  \left[ H(q_a(X))-\sum_\theta\pi(\theta)H(q_a(X\mid\theta))\right]\right\}.
 \label{eq:type-bonus}
\end{equation}
The factor equals zero at the last contact. The bonus concerns the
reading, while the belief update uses the push outcome as well when
available. The posterior-sampling control draws a type from $\pi$ and
uses its point belief to choose the opening action. It uses the
updated mixture belief to commit. The reset control starts from the
same friction prior at each contact.

\subsection{Decision loss from sensing and continuation substitution}
\label{app:decision-compression}

Fix the context and probe. Let $B$ be success on the actual post-touch
continuation and $Z=g(X)$ be a deterministic encoding of the finite reading
$X$. For each reading define the signed mass
$m_x=\prob(X=x,B=1)-\prob(X=x,B=0)$. Write $U_X$ and $U_Z$ for the optimal
gross commitment payoffs given the corresponding reading. These are
$\sum_x[m_x]_+$ and $\sum_z[\sum_{x:g(x)=z}m_x]_+$, where $[u]_+=\max(u,0)$.
Consequently,
\begin{equation}
 U_X-U_Z=\sum_z\min\!\left(
   \sum_{x:g(x)=z}[m_x]_+,\ \sum_{x:g(x)=z}[-m_x]_+
 \right).
 \label{eq:decision-compression}
\end{equation}
In each bin the coarse rule pays the positive part of net signed mass. The
difference between the fine payoffs and that net positive part is the smaller
of the positive and negative totals. The loss is strictly positive exactly
when a coarse bin combines supported readings with success probabilities
strictly above and below $1/2$. Ties contribute zero. This quantifies the
value loss under a deterministic garbling for this particular decision problem
\citep{blackwell1953}. The earlier sensing identity measures loss in Brier
gain for the local field update.

\paragraph{Information required to cover cost.}
Write $p_x=\prob(B=1\mid X=x)$, $\bar p=\E p_X$, and $e(p)=\min(p,1-p)$.
Since $V(p)=p-e(p)$, the value of adaptation is
$S=V_{\rm sample}=e_0-\E e(p_X)$ with $e_0=e(\bar p)$.
For binary entropy $h$ in nats, symmetry gives $h(p)=h(e(p))$.
Concavity gives $\E h(e(p_X))\le h(\E e(p_X))$. Applying the binary Fano bound
\citep{cover2006} in payoff units gives
\begin{equation}
 I(B;X)\ \ge\ h(e_0)-h(e_0-S).
 \label{eq:information-commit}
\end{equation}
For any fixed prior and $e\in[0,e_0]$, the posterior can take values $e$ and
$1-e$ with weights chosen to recover $\bar p$. Its posterior error is constant
at $e$ and the bound attains equality at $S=e_0-e$. When $e=1/2$, both
posteriors equal the prior. Let $k=c-(V_{\rm pre}(a)-V_0)$ be the cost that
adaptation must cover after accounting for the change in precommit payoff.
For $0<k\le e_0$, monotonicity of $h$ on $[0,1/2]$ makes
$I(B;X)\ge h(e_0)-h(e_0-k)$ necessary to break even. When $k>e_0$ even
perfect information cannot cover the cost. The screen is one-sided because
different posterior distributions can have the same information and different
decision values. This bound concerns immediate terminal reward.

\paragraph{Regret from using a restored forecast.}
For the same reading $X$, let $p(X)$ and $q(X)$ be the probabilities of actual
and restored success on matched branches and let $f(X)$ be a fitted forecast
of restored success. Thresholding $f$ at $1/2$ costs at most $2\E|p-f|$
relative to the actual oracle by the pointwise abstention bound.
Conditional on $X$, $|p-q|$ is bounded by the probability of disagreement
between matched actual and restored labels. The triangle inequality yields
\begin{equation}
 R_{\rm actual}(f)\le
 2\prob(B_{\rm actual}\ne B_{\rm restored})+2\E|q-f|.
 \label{eq:continuation-substitution}
\end{equation}
The first term is measurable from paired branches and the second is
estimation error for the restored probability given that same reading.

\paragraph{Matched-score gap and commitment regret.}
Suppose the fitted restored success forecast is $p_Q+h$ with the
exact redraw baseline. At a fixed probe and context, the pointwise
commit-or-abstain regret is at most $2|h-\delta|$ because
$p_P=p_Q+\delta$. Jensen's inequality and Proposition~\ref{prop:lower}
give the Lean-checked envelope
\begin{equation}
 R_{\rm restored}(p_Q+h\mid r)
 \le 2\sqrt{G(r)-\E[S_h\mid r]} .
 \label{eq:matched-commit-regret}
\end{equation}
A zero expected score gives the same envelope as $h=0$. A negative
expected score gives a looser envelope, which need not rank the
actual policies. For a live continuation with the same factual
reading law, the bound acquires the additional term
$2\E[|p_{\rm live}-p_P|\mid r]$. Using a fitted redraw baseline
adds $2\E[|\hat p_Q-p_Q|\mid r]$. These terms follow from the triangle
inequality and separate errors outside the local update.

\paragraph{ContactField diagnostic.}
We apply the identities retrospectively to the archived actual continuations
at each root and probe. The fine reading is the pair of the simulator state
bit and the top-down silhouette bit. Projection onto the silhouette bit
provides the nested comparison required by Eq.~\eqref{eq:decision-compression}.
We compute the finite empirical law using all 32 draws per root. Its exact
decision gap is descriptive and can be optimistic for the population gap.
For learned policies, we split the mechanisms within each root into two
disjoint halves, fit each reading's commitment rule on one half, and score on
the other, swapping halves. An unseen fine cell falls back to its coarse
rule and an unseen coarse cell falls back to the training-half root rule.
Table~\ref{tab:decision-compression} reports both comparisons. The fine
reading had positive empirical oracle value on some roots, while each
nondegenerate cross-fit interval spans zero. The screen excludes some
root--probe pairs using the empirical law and the registered probe cost.
This retrospective calculation does not test a learned screening rule.

\input{tables/study_decision_diagnostics.tex}

\subsection{Belief planning across repeated contacts}
\label{app:belief-theory}

Let $\theta$ denote the persistent hidden hypothesis, which includes friction
type and can include a contact model. The visible contexts and candidate
commands are announced for the episode. On contact $t$, the frozen model
predicts $L_t(x,b\mid a,\theta)$ for reading $x$ and success $b\in\{0,1\}$
after opening action $a$. Skip has one possible reading. The push, when
chosen, is executed after the probe. Abstaining ends the current contact
without observing $b$. The model assumes that, given $\theta$, the announced
context and chosen action determine each contact's outcome law. Earlier
contacts affect that prediction through the belief over $\theta$.

Use nonnegative belief masses $m_\theta$ and set $|m|=\sum_\theta m_\theta$.
For a fixed action and reading set $m_{axb}(\theta)=m_\theta L_t(x,b\mid a,\theta)$
and $m_{ax}=m_{ax0}+m_{ax1}$. The mass of a branch already includes the
probability of reaching it. With $F_{T+1}=0$, the reward recursion is
\begin{align}
 A_t(m,a,x)&=F_{t+1}(m_{ax}), \nonumber\\
 C_t(m,a,x)&=|m_{ax1}|-|m_{ax0}|+
   F_{t+1}(m_{ax0})+F_{t+1}(m_{ax1}), \nonumber\\
 F_t(m)&=\max_a\left\{-c(a)|m|+\sum_x\max\big(A_t(m,a,x),C_t(m,a,x)\big)\right\}.
 \label{eq:belief-backup}
\end{align}
Dividing by $|m|>0$ gives value conditional on the history represented by $m$.
For example, $F_{t+1}(m_{axb})=|m_{axb}|F_{t+1}(m_{axb}/|m_{axb}|)$ on a
positive-mass branch. The right-hand side is its probability weight
times its conditional continuation value. Zero-mass branches contribute
zero by the recursion. The implementation carries these masses in the
search and normalizes only after receiving actual feedback.

\paragraph{Optimality and mass scaling.}
Abstention carries forward one belief after the reading. Commitment earns
one unit on success or loses one on failure, and has a separate continuation
for each outcome. Inductively, each of these continuations is bounded by
the next backup and can attain it. The finite maxima select an attainable
response at every reading and then an attainable opening action. This
proves optimality over history-dependent policy trees, starting from zero
remaining contacts. A finite random mixture of trees averages their
returns and cannot improve the maximum. Scaling the incoming mass scales
every branch mass, continuation value and cost. A nonnegative scale
commutes with the finite maxima, so the whole backup scales at every
horizon. Lean checks both inductions. The optimum uses the specified
likelihood $L_t$ and reward. The experiment measures how that policy
performs when $L_t$ is learned.

\paragraph{A worked two-contact example.}
Suppose two friction types have equal prior weight. At the first
contact, skipping earns zero and reveals nothing. A probe costing
$1/4$ reveals the type perfectly and offers zero gross reward. At the
second contact, pushing succeeds under one type and fails under the
other. Without the reading the best expected reward is zero.
After the reading the agent pushes only under the successful type,
for expected second-contact reward $1/2$. The probe has greedy value
$-1/4$ and lookahead value $1/2-1/4=1/4$. This is a synthetic
example mirrored by the planner regression test.

\paragraph{Which observations distinguish the models?}
At fixed contact, action, and friction type, let
$L_{\rm dep}(x,b)$ be the shared model's joint forecast. Let
$L_{\rm ind}(x,b)=L_{\rm dep}(x)L_{\rm dep}(b)$ be the factorized model. Summing
this product over one variable recovers the other's marginal. If both
models begin with the same friction prior, they assign the same probability
to the first reading, so Bayes' rule leaves their relative weight unchanged.
After a commitment reveals $b$, a model's weight rises exactly when it
gave that feedback a larger conditional likelihood than its competitor,
provided both models had positive weight and the feedback had positive
total probability. This argument holds for the first reading. After
earlier feedback couples beliefs about type and model, a subsequent reading
can update model weights indirectly through the type distribution.
Lean checks the two marginal identities, cancellation of the common reading
likelihood, and the comparison of posterior model probability with its prior.

\paragraph{Fixed mixture and learning the contact structure.}
For structure $j$ and friction type $w$, maintain joint belief
$\pi(j,w)$. On an observed event with likelihood
$L_t(e\mid a,j,w)$, multiply each joint weight by that likelihood
and normalize. The adaptive planner carries these joint weights into
the next contact. The fixed-mixture control uses
$\tfrac12 L_{\rm dep}+\tfrac12 L_{\rm ind}$ at each type and updates
only the friction belief. Under the common initial prior this gives
the same initial predictive law.

In the explicit structure-information arm, the terminal rule itself
can trade payoff for information. Let $H_J(m)$ be entropy of the
normalized marginal on structure, with $|m|H_J(m)=0$ when $m=0$.
At reading $x$, abstention reveals only $x$ and commitment reveals
$(x,b)$, so their one-contact branch scores are
\begin{align}
 S_{\rm abstain}(x)&=-\beta |m_{ax}| H_J(m_{ax}),\nonumber\\
 S_{\rm commit}(x)&=|m_{ax1}|-|m_{ax0}|
                  -\beta\sum_b |m_{axb}|H_J(m_{axb}).
 \label{eq:structure-entropy-branches}
\end{align}
Select the larger branch score at each reading, sum over readings,
and deduct the cost. The missing prior term $\beta |m|H_J(m)$ is
common to every opening action and every policy for the contact.
Adding it back gives immediate payoff plus the expected reduction
in structure entropy from the feedback that policy actually sees.
The code sets this bonus to zero on the last contact. The
belief-lookahead comparison instead uses future predicted reward
with the same selective feedback structure.

\section{Formal guarantees for SWAP}
\label{app:lean}

\begin{figure}[H]
\centering
\includegraphics[width=.90\linewidth]{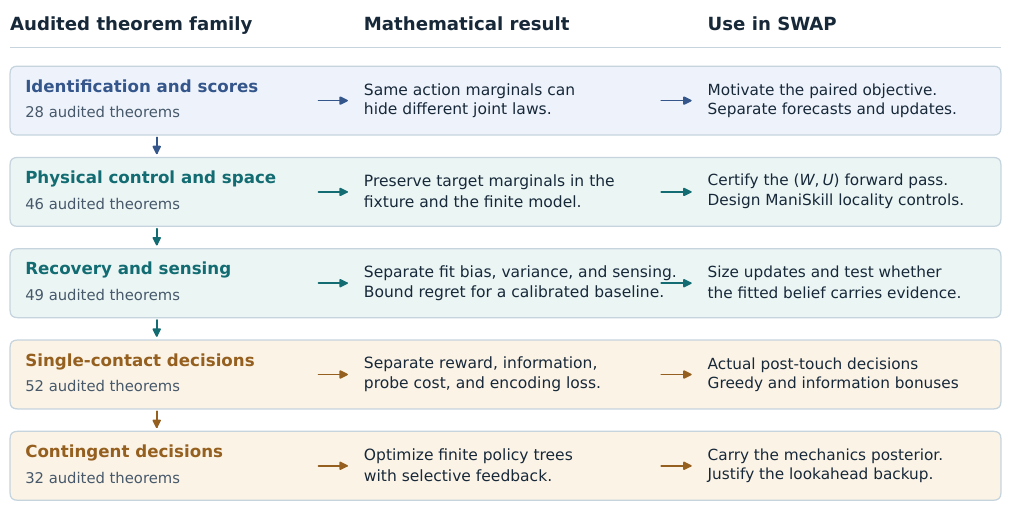}
\caption{How the \FRACTAuditedTheorems{} audited theorems support the paper. Read down
for the order of the scientific argument. Read across for the role of
each group in the analysis and experiments.}
\label{fig:lean-argument}
\end{figure}

\begin{figure}[H]
\centering
\includegraphics[width=.86\linewidth]{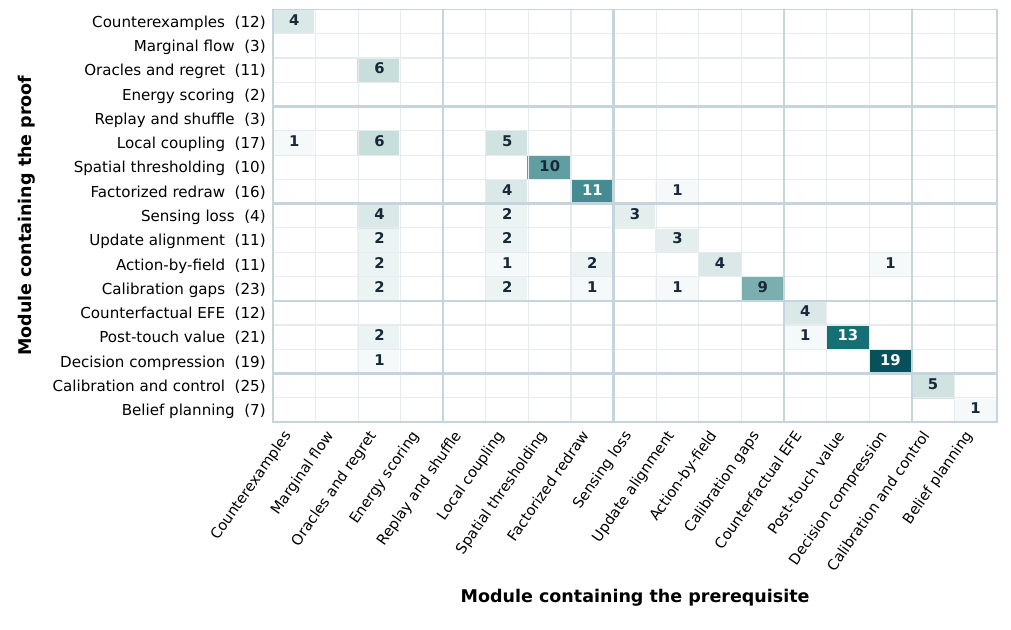}
\caption{The \FRACTProofLinks{} prerequisite links across both audits,
grouped by Lean module. Rows contain proofs and columns contain their
prerequisites. Diagonal entries are within-module reuse.
\FRACTCrossModuleLinks{} links cross modules. Project helpers are
followed until an audited theorem is reached. Blank cells are zero.}
\label{fig:lean-dependencies}
\end{figure}

The two Lean audits cover \FRACTAuditedTheorems{} theorems. The
central chain runs from the redraw that preserves marginals to the
paired score and population loss, and from a specified likelihood to
its decision guarantees. These results establish what the model and
objective compute. The held-out runs test whether the fitted updates
have the right size and whether the learned likelihood carries useful
bulk information. Figure~\ref{fig:lean-argument} connects the proof
families to those tests, and Figure~\ref{fig:lean-dependencies} records
the prerequisites.

\begin{table}[H]
\centering\small
\caption{Lean guarantees for the model, objective and figures. The companion
index gives the full statements and dependencies.}
\begin{tabular}{@{}p{.195\linewidth}p{.365\linewidth}p{.385\linewidth}@{}}
\toprule
Paper component & What the finite proof guarantees & Representative Lean theorem \\
\midrule
Model and redraw, Eqs.~(1)--(4) &
Both forecasts are probabilities and agree before touch. The
local update is zero if either decoder is insensitive to the local
slot. The simulator redraw has its own marginal and factorization
guarantees. &
\texttt{wu\_model\_valid\_probs}, \texttt{wu\_model\_marginal\_preservation},
\texttt{wu\_model\_zero\_update\_conditions}, \texttt{indep\_oracle} \\
Paired objective, Eqs.~\eqref{eq:fract-training} and \eqref{eq:fract-risk} &
The three squared errors give the full excess risk. At the
minimum both probabilities equal their oracles on supported readings. &
\texttt{paired\_loss\_excess\_risk}, \texttt{paired\_loss\_unique\_minimizer} \\
Fit calibration, Fig.~\ref{fig:gpu-recovery} &
The score gap includes squared bias and variance. Update size
sets the zero-score boundary and a frozen scale can fail on transfer. &
\texttt{matched\_score\_bias\_variance},
\texttt{transferred\_scale\_negative\_regime} \\
Persistent inference, Fig.~\ref{fig:gpu-control} &
A constant redraw permits a trivial bulk state. History-blind
joint predictions incur error if a target marginal changes. &
\texttt{collapse\_bulk\_forecasts},
\texttt{two\_contact\_joint\_excess\_positive} \\
Fitted sensing, Fig.~\ref{fig:gpu-visual} &
The fitted-score gap for nested observations includes two
estimation errors in addition to the oracle sensing loss. &
\texttt{fitted\_sensing\_gap\_decomp} \\
Belief backup, Fig.~\ref{fig:gpu-control} &
Mass scaling and exact reward maximization hold at any finite
horizon under the specified likelihood and feedback law. &
\texttt{belief\_backup\_positive\_homogeneous}, \texttt{multi\_contact\_backup\_optimal} \\
Action and field &
The four outcomes identify the conditional change in the relative value
of two pushes. Averaging over any probe's readings preserves each target
marginal. &
\texttt{action\_field\_matched\_score}, \texttt{common\_field\_preserves\_\allowbreak action\_marginals} \\
Decisions and observations &
The matched-score gap bounds regret with an exact baseline.
Marginal reading likelihood allows different latent posteriors. &
\texttt{matched\_score\_commit\_regret},
\texttt{marginal\_reading\_likelihood\_leaves\_\allowbreak posterior\_free} \\
\bottomrule
\end{tabular}
\end{table}

\paragraph{How the proofs inform the plots.}
For Fig.~\ref{fig:gpu-recovery}, alignment must cover the full squared
update, even when the scaling was chosen on another domain. The same
score identity holds for one-hot contact modes. For Fig.~\ref{fig:gpu-visual},
write $e_X=h_X-\delta$ and $e_H=h_H-\delta_H$. Under $H=e(R,X)$,
\[
 \E[S_{h_X}-S_{h_H}\mid r]
  = G_X(r)-G_H(r)+\E[e_H^2\mid r]-\E[e_X^2\mid r].
\]
This separates oracle information loss from two fitting errors.
The state and camera readouts in the benchmark are different sensing
channels. Interpreting their fitted-score difference as this oracle
loss would require establishing a nested pair of views. For
Fig.~\ref{fig:gpu-control}, the backup is optimal under the specified
likelihood. Whether feedback moves the learned bulk posterior, whether
retaining it improves reward, and the latency of the solver are
empirical measurements.

\paragraph{Extensions of the finite identities.}
The geometry gate mixes the prior and posterior local laws within
each bulk slot and keeps the bulk posterior and pre-touch marginal.
For two target actions $a,a'$, the label
$D=(B_{a,A}-B_{a,B})-(B_{a',A}-B_{a',B})$ has conditional mean
$\delta_\times$ given $(R,X)$. At fixed context, the oracle gap
of the crossed score $2gD-g^2$ is the mean squared error of
$g$ for $\delta_\times$. The live-ranking bound also includes
the redraw action gap and the change in continuation. The fixed-probe
readout bound links reading errors to reward loss, which depends
on where those errors occur.

\paragraph{Scope.}
The audited theorems use Lean's standard axioms
(\texttt{propext}, \texttt{Classical.choice}, and \texttt{Quot.sound}).
Both audits were rebuilt with a pinned toolchain (Lean v4.36.0 and
Mathlib commit \texttt{fc4f59e}), and every audited theorem passes.
The main coupling and decision statements use finite weighted laws,
and the Gaussian construction covers its specified continuous pair.
The excess-risk identity holds for any pair of forecasts. Its minimum
is attainable within a model class if that class realizes the two
oracle forecasts. The finite forward pass assigns zero to unsupported
readings and their predictive mass is zero. Simulator validity,
optimizer behaviour, latent identification and held-out performance
are empirical questions.

\end{document}

%% file: tables/study_numbers.tex
\newcommand{\NearGain}{$.0168\;[.0131,\,.0203]$}
\newcommand{\NearOracle}{$.0447\;[.0342,\,.0563]$}
\newcommand{\IndependentGain}{$.0006\;[-.0001,\,.0012]$}
\newcommand{\IndependentOracle}{$-.0039\;[-.0083,\,.0007]$}
\newcommand{\FarGain}{$.0013\;[.0003,\,.0022]$}
\newcommand{\FarOracle}{$.0041\;[-.0004,\,.0086]$}
\newcommand{\SmoothGain}{$.0210\;[.0177,\,.0242]$}
\newcommand{\SmoothOracle}{$.0445\;[.0352,\,.0550]$}
\newcommand{\SmoothNullGain}{$-.0006\;[-.0011,\,-.0001]$}
\newcommand{\SmoothNullOracle}{$.0007\;[-.0046,\,.0059]$}
\newcommand{\TransferGain}{$.0014\;[.0005,\,.0026]$}
\newcommand{\TransferOracle}{$.0098\;[.0043,\,.0161]$}
\newcommand{\FitFieldGain}{$.0227\;[.0182,\,.0271]$}
\newcommand{\FitFieldTransferGain}{$-.0002\;[-.0011,\,.0007]$}
\newcommand{\BulkGain}{$.0197\;[.0161,\,.0231]$}
\newcommand{\BulkTransferGain}{$-.0058\;[-.0104,\,-.0015]$}
\newcommand{\TableGain}{$.0000\;[-.0012,\,.0011]$}
\newcommand{\TableTransferGain}{$.0002\;[-.0019,\,.0025]$}
\newcommand{\ObsNear}{$.0211\;[.0164,\,.0260]$}
\newcommand{\ObsTransfer}{$.0002\;[-.0005,\,.0010]$}
\newcommand{\NullContrast}{$.0163\;[.0127,\,.0196]$}
\newcommand{\OffsetContrast}{$.0156\;[.0125,\,.0185]$}
\newcommand{\MotionContrast}{$-.0041\;[-.0081,\,-.0005]$}
\newcommand{\PulseGain}{$.0109\;[.0080,\,.0139]$}
\newcommand{\PulseObs}{$.0127\;[.0094,\,.0162]$}
\newcommand{\PulseOracle}{$.0284\;[.0216,\,.0358]$}
\newcommand{\PulseNull}{$.0003\;[-.0029,\,.0035]$}
\newcommand{\DirectMedian}{14.3}
\newcommand{\DirectTail}{15.9}
\newcommand{\TableMedian}{23.6}
\newcommand{\TableTail}{27.9}
\newcommand{\PulseIndependentGain}{$.0159\;[.0123,\,.0196]$}
\newcommand{\NearCRPSGain}{$.3263\;[.2076,\,.4458]$}
\newcommand{\TransferCRPSGain}{$-.2989\;[-.4241,\,-.1863]$}
\newcommand{\ControlRoots}{23,040}
\newcommand{\SmoothReplays}{46,080}
\newcommand{\SmoothMinSpeed}{0.455}
\newcommand{\PulseRoots}{19,200}
\newcommand{\ReplayMismatches}{0}
\newcommand{\CoincidentFields}{0}
\newcommand{\MatchedTrainingRate}{65.7\%}
\newcommand{\NearEventRate}{62.6\%}
\newcommand{\SmoothEventRate}{64.5\%}
\newcommand{\TransferEventRate}{91.5\%}
\newcommand{\PulseEventRate}{35.3\%}

%% file: tables/study_a6000_tables.tex
\newcommand{\WorkstationMainTable}{%
\begin{table*}[t]
\centering\small
\caption{Principal ManiSkill comparisons. Recovery rows report matched score or score difference in units of $10^{-3}$. Control rows use net reward. Stage~1 rows use their original holdout, and Stage~2 rows use freshly generated groups. The likelihood and gate comparisons are secondary. Brackets give pointwise 95\% paired group-bootstrap intervals. Carry minus reset is a separate contrast within each model and cohort.}
\label{tab:gpu-main}
\begin{tabular}{@{}llc@{}}
\toprule
Cohort & Endpoint & Estimate [interval] \\
\midrule
\multicolumn{3}{@{}l}{\textit{Local update recovery}} \\
Stage 1 & Raw twin heads, near scalar reading & $-0.69\;[-1.18,\,-0.20]$ \\
Stage 1 & Same update scaled on validation & $+0.36\;[+0.13,\,+0.61]$ \\
Stage 1 & Near minus far, raw twin heads & $+0.69\;[+0.35,\,+1.05]$ \\
Stage 1 & Frozen V-JEPA 2.1, scaled on validation & $+0.10\;[+0.01,\,+0.19]$ \\
Stage 2, fresh & Raw joint update, $\lambda>0$ & $-0.70\;[-1.34,\,-0.06]$ \\
Stage 2, fresh & Paired loss on minus off (primary) & $-0.05\;[-0.28,\,+0.18]$ \\
Stage 2, fresh & Observation likelihood minus base, standard & $+0.79\;[+0.46,\,+1.12]$ \\
Stage 2, fresh & Geometry gate minus geometry features, standard & $+0.32\;[+0.04,\,+0.60]$ \\
Stage 2, fresh & Observation likelihood minus base, short field & $+1.71\;[+1.15,\,+2.34]$ \\
Stage 2, fresh & Geometry gate minus geometry features, short field & $+0.98\;[+0.61,\,+1.41]$ \\
Stage 2, fresh & Observation likelihood minus base, short-wide & $+0.41\;[+0.17,\,+0.69]$ \\
Stage 2, fresh & Geometry gate minus geometry features, short-wide & $+0.09\;[+0.01,\,+0.18]$ \\
Stage 2, fresh & Geometry-gated score, short-wide & $+0.21\;[+0.07,\,+0.37]$ \\
\midrule
\multicolumn{3}{@{}l}{\textit{Live decision value}} \\
Stage 1 & Fixed drag, adapt minus precommit (per trial) & $+0.0394\;[+0.0220,\,+0.0572]$ \\
Stage 1 & Calibrated minus raw at $\beta=0$ (per trial) & $+0.0070\;[+0.0012,\,+0.0133]$ \\
Stage 1 & Carry minus reset, supervised mechanics (per episode) & $+0.1496\;[+0.0931,\,+0.2122]$ \\
Stage 2, fresh & Carry minus reset, learned bulk slots (per episode) & $-0.0007\;[-0.0082,\,+0.0071]$ \\
\bottomrule
\end{tabular}
\end{table*}
}

\newcommand{\WorkstationAuditTable}{%
\begin{table}[H]
\centering\small
\caption{ManiSkill development audits. Spacing is a stress test separate from the fixed-layout replay gate. All registered checks passed (22/22).}
\label{tab:gpu-audit}
\begin{tabular}{@{}lcc@{}}
\toprule
Check & 8101 & 8102 \\
\midrule
Pilot roots & 384 & 384 \\
Fresh-scene identical replay & Bitwise & Bitwise \\
Single-versus-batch label mismatches & 0 & 0 \\
Spacing branch flips, within / outside tolerance & 3 / 0 & 0 / 1 \\
Label changes from local perturbation, near / far & 32 / 0 & 38 / 0 \\
Mean within-footprint log-friction SD, 35\,mm / 2\,mm & 0.169 / 0.099 & 0.178 / 0.099 \\
\bottomrule
\end{tabular}
\end{table}
}

\newcommand{\WorkstationSplitTable}{%
\begin{table}[H]
\centering\small
\caption{Each root group has two visible contexts, four bulk draws per context, and sixteen local draws per bulk mechanism. Intervals use 5,000 paired group resamples. Training seeds are 101, 202, and 303.}
\label{tab:gpu-splits}
\begin{tabular}{@{}lrr@{}}
\toprule
Split & Groups & Count \\
\midrule
Train & 40 & 5,120 roots \\
Calibration & 30 & 3,840 roots \\
Validation & 20 & 2,560 roots \\
Standard-block holdout & 120 & 15,360 roots \\
Short-field transfer, paired subset & 40 & 5,120 roots \\
Short-wide geometry transfer & 40 & 5,120 roots \\
Disjoint belief-planning holdout & 40 & 1,280 episodes \\
\bottomrule
\end{tabular}
\end{table}
}

\newcommand{\WorkstationRecoveryTable}{%
\begin{table}[H]
\centering\small
\caption{ManiSkill recovery on standard blocks and frozen transfer. Signed alignment is $2\E[h\delta]$, squared magnitude is $\E[h^2]$, and their difference is the matched score. The scale contrast uses the same groups in both scales. The marginal audit band is $\pm 0.025$.}
\label{tab:gpu-recovery}
\begin{tabular}{@{}lc@{}}
\toprule
Metric or comparison & Estimate [interval] \\
\midrule
Raw near-scalar signed alignment & $+0.00173\;[+0.00124,\,+0.00226]$ \\
Raw near-scalar squared magnitude & $+0.00242\;[+0.00222,\,+0.00265]$ \\
Raw near-scalar shared-field Brier reduction & $+0.00066\;[-0.00076,\,+0.00209]$ \\
Raw near-binary shared-field Brier reduction & $+0.00307\;[+0.00143,\,+0.00474]$ \\
Raw near-binary matched score & $-0.00318\;[-0.00396,\,-0.00247]$ \\
Raw near-scalar score, aligned minus training shuffle & $+0.00117\;[+0.00078,\,+0.00155]$ \\
Raw near-scalar minus context-only score & $+0.00004\;[-0.00038,\,+0.00045]$ \\
Validation-selected near-scalar ridge score & $+0.00042\;[+0.00022,\,+0.00063]$ \\
Raw near-scalar score, 2\,mm minus matched 35\,mm & $-0.00095\;[-0.00179,\,-0.00018]$ \\
Scaled near-scalar score, 2\,mm transfer & $-0.00050\;[-0.00071,\,-0.00030]$ \\
Ridge score, 2\,mm transfer & $-0.00024\;[-0.00037,\,-0.00010]$ \\
Scaled near-scalar score, short-wide blocks & $-0.00006\;[-0.00018,\,+0.00005]$ \\
Ridge score, short-wide blocks & $+0.00002\;[-0.00034,\,+0.00046]$ \\
Shared minus redrawn marginal success rate & $-0.0014\;[-0.0076,\,+0.0049]$ \\
\bottomrule
\end{tabular}
\end{table}
}

\newcommand{\WorkstationDecisionTable}{%
\begin{table}[H]
\centering\small
\caption{ManiSkill post-touch reward and spending per trial. The frozen positive bonus is $\beta=1$, and the registered practical threshold is 0.015 reward. The values for spend are on test.}
\label{tab:gpu-decisions}
\begin{tabular}{@{}lcc@{}}
\toprule
Comparison & Net reward difference & Spend difference \\
\midrule
$\beta=0$ minus skip & $+0.0398\;[+0.0263,\,+0.0540]$ & $+0.0057\;[+0.0048,\,+0.0066]$ \\
Fixed drag, adapt minus precommit & $+0.0394\;[+0.0220,\,+0.0572]$ & $+0.0000\;[+0.0000,\,+0.0000]$ \\
Positive bonus minus $\beta=0$ (primary) & $+0.0048\;[-0.0001,\,+0.0105]$ & $+0.0015\;[+0.0011,\,+0.0019]$ \\
Positive bonus minus spending-matched $\beta=0$ & $+0.0034\;[-0.0004,\,+0.0081]$ & $+0.0007\;[+0.0004,\,+0.0010]$ \\
Calibrated minus raw at $\beta=0$ & $+0.0070\;[+0.0012,\,+0.0133]$ & $+0.0010\;[+0.0006,\,+0.0014]$ \\
Calibrated bonus minus calibrated $\beta=0$ & $+0.0078\;[+0.0035,\,+0.0125]$ & $+0.0021\;[+0.0016,\,+0.0027]$ \\
Calibrated bonus minus calibrated spending-matched $\beta=0$ & $+0.0077\;[+0.0033,\,+0.0125]$ & $+0.0009\;[+0.0005,\,+0.0013]$ \\
Fixed drag, adapt minus precommit, 2\,mm & $+0.0291\;[-0.0055,\,+0.0711]$ & $+0.0000\;[+0.0000,\,+0.0000]$ \\
Positive bonus minus $\beta=0$, 2\,mm & $+0.0014\;[-0.0056,\,+0.0119]$ & $+0.0016\;[+0.0010,\,+0.0023]$ \\
Calibrated spending-matched bonus contrast, 2\,mm & $-0.0023\;[-0.0094,\,+0.0049]$ & $+0.0011\;[+0.0005,\,+0.0017]$ \\
\bottomrule
\end{tabular}
\end{table}
}

\newcommand{\WorkstationBeliefTable}{%
\begin{table}[H]
\centering\small
\caption{Net reward differences per four-contact episode, decision-only CPU timings, and first-contact probe rates.}
\label{tab:gpu-belief}
\begin{tabular}{@{}lc@{}}
\toprule
Comparison or timing & Estimate \\
\midrule
Belief lookahead minus Bayesian greedy (primary) & $+0.0195\;[-0.0043,\,+0.0474]$ \\
Belief lookahead minus friction-information bonus & $+0.0146\;[-0.0072,\,+0.0379]$ \\
Friction-information bonus minus Bayesian greedy & $+0.0049\;[-0.0052,\,+0.0186]$ \\
Bayesian greedy minus resetting the prior & $+0.1496\;[+0.0931,\,+0.2122]$ \\
Bayesian greedy, CPU decision p50/p95 (ms) & 0.06 / 0.09 \\
Belief lookahead, CPU decision p50/p95 (ms) & 0.08 / 42.53 \\
Greedy, first-contact probe rate & 73.3\% \\
Lookahead, first-contact probe rate & 74.2\% \\
Lookahead / greedy, CPU decision p95 & $463\times$ \\
\bottomrule
\end{tabular}
\end{table}
}

\newcommand{\WorkstationVisualPilotTable}{%
\begin{table}[H]
\centering\small
\caption{Development-only V-JEPA 2.1 precision check. The full render archive has 97,280 clips. Timing averages the within-kind medians, bin agreement is the minimum over bin counts and clip kinds, and drift is scaled by distance to the nearest distinct FP32 embedding. The pilot measures feature stability and runtime.}
\label{tab:gpu-visual-pilot}
\begin{tabular}{@{}lrrr@{}}
\toprule
Precision & Encoder ms/clip & Pilot bin agreement & Relative drift, median range \\
\midrule
FP32 reference & 828 & -- & -- \\
TF32 & 730 & 99.2\% & 0.028--0.036 \\
BF16 & 141 & 93.8\% & 0.379--0.485 \\
FP16 & 141 & 100.0\% & 0.035--0.049 \\
\bottomrule
\end{tabular}
\end{table}
}

\newcommand{\WorkstationVisualDecisionTable}{%
\begin{table}[H]
\centering\footnotesize
\setlength{\tabcolsep}{4pt}
\caption{Frozen visual decisions on the standard-block holdout at $\beta=0$. Reward is net reward per trial; differences are in units of $10^{-2}$ reward per trial. Every view feeds the same planner through train-fitted $k$-means bins of its features, with the bin count and positive bonus $\beta_+$ chosen on validation. The state row bins the probe scalars and is the reference here. The shuffle trains on clips permuted within group, context and bulk mechanism. Unused branches were masked in every decision.}
\label{tab:gpu-visual-decisions}
\begin{tabular}{@{}lcclccc@{}}
\toprule
View & Bins & $\beta_+$ & Reward & Minus binned state & Aligned minus shuffled & Minus skip \\
\midrule
Binned state scalars & 8 & 1 & 0.477 & -- & $+0.91\;[+0.45,\,+1.41]$ & $+4.41\;[+3.01,\,+5.87]$ \\
Tracked motion & 16 & 0.5 & 0.468 & $-0.89\;[-1.82,\,+0.01]$ & $+0.62\;[+0.09,\,+1.27]$ & $+3.73\;[+2.39,\,+5.13]$ \\
Frozen V-JEPA 2.1 & 4 & 0.25 & 0.445 & $-3.16\;[-4.24,\,-2.11]$ & $+0.68\;[+0.30,\,+1.11]$ & $+1.36\;[+0.55,\,+2.26]$ \\
Pre-touch RGB & 4 & 0.1 & 0.426 & $-5.12\;[-6.71,\,-3.65]$ & $+0.00\;[+0.00,\,+0.00]$ & $-0.41\;[-0.99,\,+0.22]$ \\
\bottomrule
\end{tabular}
\end{table}
}

\newcommand{\WorkstationVisualBonusTable}{%
\begin{table}[H]
\centering\footnotesize
\setlength{\tabcolsep}{4pt}
\caption{Positive-bonus contrasts for each view on the standard-block holdout and the paired 2\,mm transfer, in units of $10^{-2}$ net reward per trial. The bonus is frozen at the validation choice $\beta_+$ of Table~\ref{tab:gpu-visual-decisions}.}
\label{tab:gpu-visual-bonus}
\begin{tabular}{@{}lcccc@{}}
\toprule
 & \multicolumn{2}{c}{Standard holdout} & \multicolumn{2}{c}{2\,mm transfer} \\ \cmidrule(lr){2-3}\cmidrule(lr){4-5}
View & Bonus minus $\beta=0$ & Bonus minus matched & Bonus minus $\beta=0$ & Aligned minus shuffled \\
\midrule
Binned state scalars & $+0.13\;[-0.28,\,+0.56]$ & $-0.16\;[-0.47,\,+0.16]$ & $-0.03\;[-0.92,\,+0.91]$ & $+0.57\;[-0.08,\,+1.26]$ \\
Tracked motion & $+0.08\;[-0.15,\,+0.31]$ & $-0.10\;[-0.31,\,+0.13]$ & $-0.50\;[-1.02,\,-0.06]$ & $-0.35\;[-0.84,\,+0.08]$ \\
Frozen V-JEPA 2.1 & $+0.38\;[+0.12,\,+0.68]$ & $+0.18\;[+0.01,\,+0.41]$ & $+0.26\;[-0.07,\,+0.78]$ & $+0.03\;[-0.64,\,+0.71]$ \\
Pre-touch RGB & $-0.01\;[-0.01,\,+0.00]$ & $+0.04\;[-0.14,\,+0.25]$ & $-0.01\;[-0.02,\,+0.00]$ & $+0.00\;[+0.00,\,+0.00]$ \\
\bottomrule
\end{tabular}
\end{table}
}

\newcommand{\WorkstationVisualRecoveryTable}{%
\begin{table}[H]
\centering\scriptsize
\setlength{\tabcolsep}{4pt}
\caption{Paired recovery from the near probe clip, in units of $10^{-3}$. Heads take the visible context and the view's features, without quantization. The matched score is the raw update on standard blocks; scaled scores apply the validation multiplier of each training seed. V-JEPA denotes the frozen V-JEPA 2.1 features and motion the tracked-centroid view. Shuffled arms train on clips permuted within group, context and bulk mechanism. The state row is the registered state arm. Pre-touch RGB cannot see the probe and its shuffled arm is identical.}
\label{tab:gpu-visual-recovery}
\begin{tabular}{@{}lccccc@{}}
\toprule
 & \multicolumn{2}{c}{Raw update, standard} & \multicolumn{3}{c}{Validation-scaled score} \\ \cmidrule(lr){2-3}\cmidrule(lr){4-6}
Arm & Matched & Alignment & Standard & 2\,mm & Short-wide \\
\midrule
State scalars & $-0.69\;[-1.18,\,-0.20]$ & $+1.73\;[+1.24,\,+2.26]$ & $+0.36\;[+0.13,\,+0.61]$ & $-0.50\;[-0.71,\,-0.30]$ & $-0.06\;[-0.18,\,+0.05]$ \\
V-JEPA & $-1.96\;[-2.66,\,-1.28]$ & $+1.15\;[+0.51,\,+1.82]$ & $+0.10\;[+0.01,\,+0.19]$ & $-0.03\;[-0.08,\,+0.02]$ & $-0.02\;[-0.04,\,+0.01]$ \\
V-JEPA, shuffled & $-1.98\;[-2.59,\,-1.39]$ & $-0.12\;[-0.69,\,+0.44]$ & $+0.00\;[+0.00,\,+0.00]$ & $+0.00\;[+0.00,\,+0.00]$ & $+0.00\;[+0.00,\,+0.00]$ \\
Motion & $-3.10\;[-3.91,\,-2.31]$ & $+2.13\;[+1.32,\,+3.01]$ & $+0.23\;[+0.01,\,+0.47]$ & $-0.48\;[-0.68,\,-0.31]$ & $-0.02\;[-0.11,\,+0.08]$ \\
Motion, shuffled & $-4.27\;[-5.24,\,-3.35]$ & $+1.41\;[+0.54,\,+2.31]$ & $+0.08\;[-0.12,\,+0.28]$ & $-0.46\;[-0.62,\,-0.30]$ & $-0.06\;[-0.18,\,+0.07]$ \\
Pre-touch RGB & $-0.47\;[-0.77,\,-0.18]$ & $+0.14\;[-0.11,\,+0.41]$ & $+0.00\;[-0.00,\,+0.01]$ & $-0.00\;[-0.01,\,+0.00]$ & $-0.00\;[-0.01,\,+0.01]$ \\
\bottomrule
\end{tabular}
\end{table}
}

\newcommand{\WorkstationVisualReadoutTable}{%
\begin{table}[H]
\centering\footnotesize
\caption{Unregistered training-split diagnostic (5,120 clips per kind, 5-fold cross-validation over groups). Each fold refits the registered reduction. A ridge readout predicts the probe reading and the block motion; $k$-means bins with the registered seed predict the majority training reading of each bin. Accuracies are in percent.}
\label{tab:gpu-visual-readout}
\begin{tabular}{@{}llcccc@{}}
\toprule
Clip & View & Base rate & Linear reading & Motion $R^2$ & Bins (4 / 8 / 16) \\
\midrule
Drag & Frozen V-JEPA 2.1 & 52.1 & 99.8 & 0.991 & 60.5 / 62.7 / 57.4 \\
 & Tracked motion & 52.1 & 99.9 & 0.980 & 99.7 / 99.8 / 99.8 \\
 & Pre-touch RGB & 52.1 & 52.8 & $<0$ & 48.7 / 46.7 / 45.7 \\
 & Visible context & 52.1 & 53.1 & $<0$ & 47.3 / 47.3 / 51.1 \\
\midrule
Press & Frozen V-JEPA 2.1 & 59.8 & 99.8 & 0.985 & 65.4 / 85.4 / 64.5 \\
 & Tracked motion & 59.8 & 99.9 & 0.948 & 99.9 / 99.9 / 99.9 \\
 & Pre-touch RGB & 59.8 & 50.9 & $<0$ & 59.8 / 54.1 / 56.4 \\
 & Visible context & 59.8 & 66.5 & 0.148 & 61.7 / 62.9 / 59.2 \\
\midrule
Near & Frozen V-JEPA 2.1 & 52.4 & 99.7 & 0.991 & 62.9 / 57.1 / 66.6 \\
 & Tracked motion & 52.4 & 99.9 & 0.978 & 99.3 / 99.9 / 99.9 \\
 & Pre-touch RGB & 52.4 & 45.7 & $<0$ & 50.4 / 45.0 / 44.0 \\
 & Visible context & 52.4 & 52.9 & $<0$ & 47.1 / 47.4 / 51.2 \\
\bottomrule
\end{tabular}
\end{table}
}

\newcommand{\WorkstationVisualCostTable}{%
\begin{table}[H]
\centering\small
\caption{Visual system cost on one RTX A6000, batch one after warm-up, in milliseconds. Peak memory was 1.5\,GB. Recording the causal probe clip takes 0.8\,s. Offline encoding of all 97,280 clips at batch eight took 5.7 process-hours, or 4.7 clips/s per process, with peak memory 3.7\,GB.}
\label{tab:gpu-visual-cost}
\begin{tabular}{@{}lrr@{}}
\toprule
Stage & Median & 95th percentile \\
\midrule
Render one frame & 0.27 & 0.28 \\
Official preprocessing, CPU & 60.04 & 65.53 \\
Preprocessed clip to GPU & 8.31 & 8.40 \\
Raw uint8 clip to GPU & 2.19 & 2.23 \\
V-JEPA 2.1 encoder, FP16 & 154.13 & 155.17 \\
Visual decision head & 0.07 & 0.08 \\
Decision search & 0.05 & 0.06 \\
State head, reference & 0.39 & 0.40 \\
\bottomrule
\end{tabular}
\end{table}
}
\newcommand{\ContactFieldAdaptation}{$+0.1701\;[+0.1484,\,+0.1916]$}
\newcommand{\WorkstationRecoveryScaleTable}{%
\begin{table}[H]
\centering\footnotesize
\setlength{\tabcolsep}{4pt}
\caption{Recovery on standard test blocks. The raw and validation-scaled scores use units of $10^{-3}$. The state-reference percentage divides the scaled score by the fitted scaled state score on the same roots. Ratios use paired object/material bootstrap resamples and brackets give pointwise 95\% intervals.}
\label{tab:gpu-recovery-scale}
\begin{tabular}{@{}lccc@{}}
\toprule
View & Raw score & Scaled score & \% of state \\
\midrule
State scalars & $-0.69\;[-1.18,\,-0.20]$ & $+0.36\;[+0.13,\,+0.61]$ & 100 (reference) \\
Frozen V-JEPA 2.1 & $-1.96\;[-2.66,\,-1.28]$ & $+0.10\;[+0.01,\,+0.19]$ & $+27.1\;[+3.9,\,+75.9]$ \\
\bottomrule
\end{tabular}
\end{table}
}

\newcommand{\WorkstationBoundaryImpactTable}{%
\begin{table}[H]
\centering\footnotesize
\setlength{\tabcolsep}{4pt}
\caption{Fixed-drag adaptation versus precommitment on standard blocks, with the same live outcomes and probe cost. Gain per changed decision divides overall gain by the fraction of commit/abstain decisions that change. Intervals resample whole groups and use common draws for ratios.}
\label{tab:gpu-boundary-impact}
\begin{tabular}{@{}lc@{}}
\toprule
Endpoint & All standard roots \\
\midrule
Roots / groups with support & 15,360 / 120 \\
Commit/abstain changes (\%) & $+11.6\;[+9.2,\,+14.0]$ \\
Brier reduction ($10^{-2}$) & $+1.91\;[+1.49,\,+2.34]$ \\
Relative Brier reduction (\%) & $+9.9\;[+7.9,\,+11.9]$ \\
Net reward gain per trial & $+0.039\;[+0.022,\,+0.057]$ \\
Net reward gain per changed decision & $+0.340\;[+0.218,\,+0.445]$ \\
\bottomrule
\end{tabular}
\end{table}
}
\newcommand{\WorkstationStageTwoRecoveryTable}{%
\begin{table}[H]
\centering\footnotesize
\setlength{\tabcolsep}{4pt}
\caption{Joint factorized model (Section~\ref{sec:training}): raw matched update scores and paired contrasts in units of $10^{-3}$, near-probe state scalars unless stated. The primary arms share the validation-selected architecture ($K_W=16$, $K_U=4$, width 128), roots and training seeds 101, 202 and 303. Fresh cohorts were generated with the unchanged fixture and opened once after the freeze. The last column reuses the Stage~1 holdout and is retrospective. The twin, scaled-twin and ridge rows are the frozen G2 estimators. The 2\,mm row pairs each 2\,mm root with its 35\,mm counterpart.}
\label{tab:gpu-stage2-recovery}
\begin{tabular}{@{}lcccc@{}}
\toprule
 & \multicolumn{3}{c}{Fresh holdout} & Retrospective \\ \cmidrule(lr){2-4}\cmidrule(lr){5-5}
Arm & 35\,mm & 2\,mm & Short-wide & 35\,mm \\
\midrule
Joint $W,U$, $\lambda=1$ & $-0.70\;[-1.34,\,-0.06]$ & $-2.58\;[-3.62,\,-1.67]$ & $-0.09\;[-0.42,\,+0.26]$ & $+0.10\;[-0.40,\,+0.58]$ \\
Joint $W,U$, $\lambda=0$ & $-0.65\;[-1.25,\,-0.05]$ & $-2.16\;[-3.01,\,-1.46]$ & $+0.17\;[-0.21,\,+0.64]$ & $-0.01\;[-0.47,\,+0.45]$ \\
Twin heads, raw & $-1.41\;[-2.02,\,-0.80]$ & $-2.57\;[-3.18,\,-2.03]$ & $-0.22\;[-0.51,\,+0.10]$ & $-0.69\;[-1.18,\,-0.20]$ \\
Twin heads, scaled & $-0.05\;[-0.34,\,+0.24]$ & $-0.64\;[-0.94,\,-0.38]$ & $+0.16\;[+0.02,\,+0.32]$ & $+0.36\;[+0.13,\,+0.61]$ \\
Ridge update & $+0.22\;[-0.03,\,+0.50]$ & $-0.39\;[-0.62,\,-0.18]$ & $-0.06\;[-0.29,\,+0.18]$ & $+0.42\;[+0.22,\,+0.63]$ \\
Geometry features & $-0.26\;[-0.65,\,+0.12]$ & $-1.31\;[-1.80,\,-0.86]$ & $+0.12\;[-0.03,\,+0.30]$ & $+0.15\;[-0.14,\,+0.45]$ \\
Features and gate & $+0.06\;[-0.21,\,+0.32]$ & $-0.32\;[-0.49,\,-0.17]$ & $+0.21\;[+0.07,\,+0.37]$ & $+0.40\;[+0.16,\,+0.64]$ \\
With $\gamma=0.05$, $\lambda=1$ & $+0.09\;[-0.32,\,+0.50]$ & $-0.86\;[-1.34,\,-0.46]$ & $+0.31\;[-0.03,\,+0.68]$ & $+0.65\;[+0.32,\,+1.00]$ \\
Slip bit, $\lambda=1$ & $-0.23\;[-0.73,\,+0.27]$ & $-1.55\;[-2.38,\,-0.89]$ & $+0.18\;[+0.06,\,+0.33]$ & $+0.27\;[-0.19,\,+0.69]$ \\
Far probe, $\lambda=1$ & $-1.02\;[-1.49,\,-0.55]$ & $-1.53\;[-2.27,\,-0.92]$ & $-0.10\;[-0.34,\,+0.15]$ & $-0.63\;[-1.01,\,-0.24]$ \\
\midrule
Primary: $\lambda>0$ minus $\lambda=0$ & $-0.05\;[-0.28,\,+0.18]$ & $-0.42\;[-0.76,\,-0.10]$ & $-0.27\;[-0.52,\,-0.04]$ & $+0.11\;[-0.09,\,+0.32]$ \\
$\lambda>0$ minus scaled twins & $-0.65\;[-1.16,\,-0.14]$ & $-1.94\;[-2.75,\,-1.22]$ & $-0.25\;[-0.50,\,-0.00]$ & $-0.26\;[-0.69,\,+0.16]$ \\
$\lambda>0$ minus ridge & $-0.92\;[-1.48,\,-0.38]$ & $-2.18\;[-3.07,\,-1.43]$ & $-0.03\;[-0.45,\,+0.40]$ & $-0.32\;[-0.77,\,+0.10]$ \\
$\gamma=0.05$ minus $\gamma=0$, $\lambda>0$ & $+0.79\;[+0.46,\,+1.12]$ & $+1.71\;[+1.15,\,+2.34]$ & $+0.41\;[+0.17,\,+0.69]$ & $+0.55\;[+0.30,\,+0.80]$ \\
Gate minus features & $+0.32\;[+0.04,\,+0.60]$ & $+0.98\;[+0.61,\,+1.41]$ & $+0.09\;[+0.01,\,+0.18]$ & $+0.25\;[+0.01,\,+0.48]$ \\
2\,mm minus 35\,mm, $\lambda>0$ & -- & $-2.42\;[-4.22,\,-0.66]$ & -- & $-1.65\;[-2.66,\,-0.71]$ \\
\bottomrule
\end{tabular}
\end{table}
}

\newcommand{\WorkstationStageTwoVideoTable}{%
\begin{table}[H]
\centering\footnotesize
\setlength{\tabcolsep}{4pt}
\caption{Frozen V-JEPA~2.1 recovery with the joint model, in units of $10^{-3}$. One encoder pass gives the mean of all tokens (pooled) and of the patches covering the block in each tubelet (region). Both views use train-only PCA to 64 components and $k$-means bins chosen on validation (16 pooled, 16 region), with the state model's capacity and $\lambda$. Shuffled arms permute training readings within group, context and bulk mechanism. PCA-16 replaces the bins by a diagonal Gaussian on 16 components. G3 pooled twins are the frozen Stage~1 heads.}
\label{tab:gpu-stage2-video}
\begin{tabular}{@{}lcccc@{}}
\toprule
 & \multicolumn{3}{c}{Fresh holdout} & Retrospective \\ \cmidrule(lr){2-4}\cmidrule(lr){5-5}
Arm & 35\,mm & 2\,mm & Short-wide & 35\,mm \\
\midrule
State scalars, $\lambda>0$ & $-0.70\;[-1.34,\,-0.06]$ & $-2.58\;[-3.62,\,-1.67]$ & $-0.09\;[-0.42,\,+0.26]$ & $+0.10\;[-0.40,\,+0.58]$ \\
Pooled V-JEPA bins & $+0.04\;[-0.32,\,+0.39]$ & $-0.62\;[-0.92,\,-0.33]$ & $+0.14\;[-0.04,\,+0.34]$ & $+0.53\;[+0.23,\,+0.83]$ \\
Region V-JEPA bins & $-0.51\;[-0.80,\,-0.25]$ & $-0.23\;[-0.45,\,+0.01]$ & $-0.05\;[-0.10,\,-0.01]$ & $-0.37\;[-0.57,\,-0.17]$ \\
Pooled bins, shuffled & $+0.17\;[-0.03,\,+0.36]$ & $-0.19\;[-0.33,\,-0.05]$ & $+0.09\;[+0.01,\,+0.20]$ & $+0.43\;[+0.26,\,+0.61]$ \\
Region bins, shuffled & $-0.25\;[-0.41,\,-0.09]$ & $-0.21\;[-0.36,\,-0.06]$ & $-0.05\;[-0.11,\,-0.01]$ & $-0.21\;[-0.35,\,-0.07]$ \\
Pooled PCA-16 & $-0.30\;[-0.69,\,+0.06]$ & $-0.98\;[-1.40,\,-0.61]$ & $+0.06\;[-0.21,\,+0.38]$ & $-0.22\;[-0.51,\,+0.08]$ \\
Region PCA-16 & $-0.50\;[-1.05,\,+0.02]$ & $-1.33\;[-1.74,\,-0.96]$ & $-0.04\;[-0.43,\,+0.40]$ & $+0.02\;[-0.43,\,+0.49]$ \\
G3 pooled twins & $-2.16\;[-2.78,\,-1.53]$ & $-3.03\;[-3.97,\,-2.22]$ & $-0.49\;[-0.77,\,-0.25]$ & $-1.96\;[-2.66,\,-1.28]$ \\
\midrule
Region minus pooled, bins & $-0.55\;[-1.06,\,-0.06]$ & $+0.39\;[+0.05,\,+0.80]$ & $-0.19\;[-0.40,\,-0.01]$ & $-0.90\;[-1.24,\,-0.56]$ \\
Pooled aligned minus shuffled & $-0.13\;[-0.31,\,+0.04]$ & $-0.43\;[-0.59,\,-0.27]$ & $+0.05\;[-0.05,\,+0.14]$ & $+0.09\;[-0.04,\,+0.23]$ \\
Region aligned minus shuffled & $-0.27\;[-0.43,\,-0.11]$ & $-0.02\;[-0.15,\,+0.12]$ & $+0.00\;[-0.03,\,+0.04]$ & $-0.16\;[-0.32,\,-0.02]$ \\
Region minus pooled, PCA-16 & $-0.19\;[-0.59,\,+0.18]$ & $-0.35\;[-0.60,\,-0.11]$ & $-0.10\;[-0.49,\,+0.29]$ & $+0.24\;[-0.15,\,+0.63]$ \\
\bottomrule
\end{tabular}
\end{table}
}

\newcommand{\WorkstationStageTwoControlTable}{%
\begin{table}[H]
\centering\footnotesize
\setlength{\tabcolsep}{2.5pt}
\caption{Four-contact Bayesian greedy control on the joint model's bulk slots. Live slip-bit and outcome heads sit on the locked positive-$\lambda$ backbone, chosen by calibration likelihood. Carry keeps the posterior over $W$ across contacts; reset restarts from the prior. Reward and spend are per four-contact episode; the probe column also gives the share of contacts whose decision differs between the policies. Entropy is that of the bulk belief before contact 4 (nats; uniform over 16 slots is 2.773). Latency is the batch-one decision time on CPU in milliseconds. A masking audit that randomizes unrevealed branches left every decision and reward unchanged.}
\label{tab:gpu-stage2-control}
\begin{tabular}{@{}llccccc@{}}
\toprule
Cohort & Policy & Episode reward & Spend & Probe rate by contact & Entropy & p95 ms \\
\midrule
Fresh & Carry & $+1.870\;[+1.498,\,+2.236]$ & $+0.031\;[+0.024,\,+0.038]$ & 0.54/0.54/0.53/0.54 & 2.670 & 0.10 \\
 & Reset & $+1.871\;[+1.497,\,+2.237]$ & $+0.031\;[+0.024,\,+0.038]$ & 0.54/0.54/0.54/0.54 & 2.692 & 0.07 \\
 & Carry $-$ reset & $-0.0007\;[-0.0082,\,+0.0071]$ & $-0.0000\;[-0.0003,\,+0.0002]$ & differ 0.9\% &  &  \\
Retrospective & Carry & $+1.759\;[+1.447,\,+2.091]$ & $+0.034\;[+0.028,\,+0.040]$ & 0.58/0.59/0.59/0.59 & 2.673 & 0.07 \\
 & Reset & $+1.753\;[+1.439,\,+2.083]$ & $+0.034\;[+0.028,\,+0.040]$ & 0.58/0.58/0.58/0.58 & 2.695 & 0.06 \\
 & Carry $-$ reset & $+0.0058\;[-0.0012,\,+0.0145]$ & $+0.0001\;[-0.0002,\,+0.0005]$ & differ 1.4\% &  &  \\
\bottomrule
\end{tabular}
\end{table}
}

\newcommand{\WorkstationStageTwoDiagnosticsTable}{%
\begin{table}[H]
\centering\small
\caption{Joint-model diagnostics on the fresh and corresponding earlier groups. The first four rows use $10^{-3}$ matched-score or alignment units and pointwise group-bootstrap intervals. The gate weight gives the fraction of the modeled local update kept by the geometry gate. Log-friction variation is measured after support-pad averaging on the paired scale cohorts.}
\label{tab:gpu-stage2-diagnostics}
\begin{tabular}{@{}lcc@{}}
\toprule
Measurement & Fresh & Retrospective \\
\midrule
Standard slip-bit fit, $\lambda>0$ minus $\lambda=0$ & $+0.21\;[+0.04,\,+0.38]$ & $+0.30\;[+0.11,\,+0.53]$ \\
Short-wide, gate minus features & $+0.09\;[+0.01,\,+0.18]$ & $-0.00\;[-0.15,\,+0.12]$ \\
Standard video, pooled minus frozen Stage 1 twins & $+2.19\;[+1.51,\,+2.88]$ & $+2.49\;[+1.82,\,+3.19]$ \\
Primary joint model, alignment on 2\,mm & $-0.25\;[-1.02,\,+0.38]$ & $-0.15\;[-0.63,\,+0.33]$ \\
\midrule
Mean gate weight, standard blocks & 0.49 & 0.52 \\
Mean gate weight, short-wide & 0.40 & 0.41 \\
Mean gate weight, 2\,mm field & 0.48 & 0.49 \\
Effective log-friction SD, standard blocks & 0.248 & 0.248 \\
Effective log-friction SD, 2\,mm field & 0.099 & 0.099 \\
\bottomrule
\end{tabular}
\end{table}
}

\newcommand{\WorkstationStageTwoComputeTable}{%
\begin{table}[H]
\centering\small
\caption{GPU process hours across the full run and measured batch-one recovery latency. The GPU hours sum concurrent processes and exclude work lost to the restarts. CPU decision latency appears in Table~\ref{tab:gpu-stage2-control}.}
\label{tab:gpu-stage2-compute}
\begin{tabular}{@{}lcc@{}}
\toprule
Measurement & Run total or fresh timing & Retrospective timing \\
\midrule
Simulation GPU-hours & 4.90 & -- \\
Rendering GPU-hours & 2.01 & -- \\
Frozen encoding GPU-hours & 3.76 & -- \\
Model fitting GPU-hours & 0.18 & -- \\
Total GPU-hours & 10.85 & -- \\
GPU forward, batch-one p50 (ms) & 2.56 & 1.28 \\
GPU forward, batch-one p95 (ms) & 2.74 & 1.33 \\
\bottomrule
\end{tabular}
\end{table}
}

%% file: tables/proof_counts.tex
\newcommand{\FRACTAuditedTheorems}{207}
\newcommand{\FRACTProofLinks}{135}
\newcommand{\FRACTCrossModuleLinks}{38}

%% file: sections/study_a6000.tex
\subsection{Stage 1: paired recovery and state-based control}
\label{app:a6000}

\paragraph{Fixture and development.}
The task runs on NVIDIA RTX A6000 GPUs with ManiSkill 3.0.1,
SAPIEN 3.0.3 and PhysX 5.3.1. A virtual spring--damper pusher
applies a capped wrench at a body-fixed location in a fixed world
direction. The finite task varies the visible command and geometry
and hides mass, centre of mass, and bulk friction. The friction
coefficient on each support pad tracks a footprint average of the
material-fixed log-friction field as the block moves. The factual
probe reports slip, with additional scalar readouts available in the
recovery study. The target reports slide before tip. A force-capped
stall counts as failure. For the placement comparison, a controlled
shift before the factual drag moves its footprint while the target
still starts at the original root.

We adjusted the simulation step on development objects after a
uniform-friction test found that the coarser step allowed subthreshold
creep to trigger the probe reading. In-place restores could carry
contact caches across branches. We therefore rebuild a fresh scene
for each restored branch. In the reward study the target after a probe
keeps the live scene, including its state and contact history.
The fixed-layout replay, redraw, camera and sub-scene checks pass
(Table~\ref{tab:gpu-audit}). Changing the sub-scene spacing is a
separate stress test. It changes a few event labels, including one
case just outside the preregistered boundary tolerance. The reported
cohorts use the fixed registered layout. Support-pad averaging
weakens the short field. The scale transfer therefore tests both
shorter correlations and weaker effective variation.

\WorkstationAuditTable

\paragraph{Splits and inference.}
We freeze the registered decision and recovery analyses on development
splits before scoring the main holdout. The calibration group split is
separate from training and validation. The decision and recovery
studies share the main roots. At each object/material group we sample
visible contexts, hidden bulk mechanisms within each context, and
paired local draws within each mechanism. The short-field test reuses
the non-field variables of a subset of the main holdout. The short-wide
split uses separate groups. Belief planning uses a disjoint test set.
Table~\ref{tab:gpu-splits} gives the data counts and bootstrap settings.
Every learned contrast averages training seeds within each group before
resampling whole matched groups. The archive records the registration,
frozen fits, shard and code hashes, and the group-level scores.

\WorkstationSplitTable

\paragraph{Controls for detecting and sizing an update.}
The primary near-scalar comparison uses twin heads trained on shared
or independently redrawn targets. Near and far placements test
whether alignment follows contact. A within-mechanism training
shuffle tests whether the model uses local pairing beyond context
and bulk. Validation scaling and the direct ridge fit test the size of
that update. Table~\ref{tab:gpu-recovery} includes the slip-bit
view, where a Brier gain on shared outcomes coexists with a
negative matched score, and the field and geometry transfers.
The target-rate audit checks for an imbalance at finite sample
size. The marginal identity follows from the redraw law.

\WorkstationRecoveryTable

\paragraph{Calibration and the bonus ablation.}
The primary comparison changes only the target-information term
in Eq.~\eqref{eq:reward-efe}. It uses shared learned outcome and
observation heads, a common action set, the same costs, and the same
terminal rule. The validation spending-matched comparison varies a
price parameter for the reward-only policy and mixes bracketing policies
when needed. Test reward always deducts the original costs. The bonus
still changes the mix of probes and the spending match is approximate
on test. The separate calibration comparison adjusts the reading and success
probabilities on the calibration groups. The raw press forecast is
overconfident near the decision boundary, while the drag forecast is
closer to the observed frequency. Calibration improves the zero-bonus
policy. The calibrated spending-matched bonus is a positive secondary
comparison on the main holdout, below the practical threshold.
The same comparison has a negative point estimate and an interval
spanning zero on short-field transfer.
Table~\ref{tab:gpu-decisions} reports reward and spending separately.

\WorkstationDecisionTable

\paragraph{Impact on commitment.}
The fixed-drag policies face the same live targets and pay the same
cost. Their reward differs only on trials where they make different
commitment decisions. Dividing the paired reward gain by the fraction
of changed decisions gives reward gained per change. Table~\ref{tab:gpu-boundary-impact}
also reports Brier reduction on the common holdout.

\WorkstationBoundaryImpactTable

\paragraph{Four contacts.}
The announced contexts form episodes with persistent bulk mechanics
and fresh local patches. Greedy, lookahead and the information-bonus
heuristic use a common likelihood model and empirical prior over
training mechanisms. The posterior updates with the selected probe
reading and, on commitment, the realized target outcome. The reset
control uses the same prior at each contact. The reward difference
between greedy and reset supports carrying the belief. The lookahead
search has a longer latency tail. Both strategies already probe on
most first contacts, so the greedy policy starts acquiring useful
feedback while selecting for current payoff. The reward advantage of
lookahead over greedy remains uncertain. Table~\ref{tab:gpu-belief}
gives the episode contrasts, first-contact probe rates and CPU times.

\WorkstationBeliefTable

\subsection{Stage 1: what frozen visual readouts retain}
\label{app:a6000-visual}

\paragraph{Views and protocol.}
The visual study uses clips aligned to the same state-study branches.
Each clip holds one frame before the probe and the 24 probe frames
that end at the readout, before the target push. The virtual pusher
has no rendered geometry. The image contains the block and table.
We compare a pre-touch RGB view, a tracked-centroid motion view,
frozen V-JEPA~2.1 features \citep{murlabadia2026}, and the state
reference. Each view has a matched training shuffle within group,
context and bulk mechanism. The ViT-L/16 encoder at 384 pixels sees
the probe frames through the official evaluation transform. We
mean-pool its final-layer tokens and keep 64 principal components
fitted on training clips. Recovery fits the paired heads to the
visible context and these components. For decision making, the
finite visual reading law uses a train-fitted $k$-means quantizer
with bin count selected by validation reward at $\beta=0$. Before
choosing a probe, the planner integrates over predicted bins. After
acting, it sees the selected probe's bin. All views were frozen
together once the development features existed, and the holdout
features were scored once.

\paragraph{Amendments before the freeze.}
A precision pilot compared the same development clips encoded at
different precisions. Float16 preserved the pilot bin assignments,
with drift similar to TF32 and much smaller than bfloat16 for these
small motions, at about a sixth of the FP32 time
(Table~\ref{tab:gpu-visual-pilot}). The registration was amended to
float16 before any V-JEPA feature was used. The bin-count rule was
also amended before the freeze. Joint log loss includes the cost of
predicting the bin itself, so scores for different discretizations
measure different events. The development dry run favored the fewest
bins. Validation reward at $\beta=0$ selects the count instead.

\WorkstationVisualPilotTable

\paragraph{Decisions.}
Every view that sees the probe beats its shuffled control, and
pre-touch RGB, which cannot see the reading, does not
(Table~\ref{tab:gpu-visual-decisions}). V-JEPA bins improve on
skipping the probe, but the V-JEPA planner earns less than the same
planner on binned state scalars. The tracked-motion view comes close
to the state reference. Only the V-JEPA planner shows a positive
bonus effect, including against the spending-matched control, and
the effect is far below the practical threshold. On the 2\,mm
transfer no bonus contrast shows a clear positive effect. The raw
motion bonus reduces reward, and the aligned-minus-shuffled gains
are uncertain
(Table~\ref{tab:gpu-visual-bonus}).

\WorkstationVisualDecisionTable

\WorkstationVisualBonusTable

\paragraph{Recovery.}
V-JEPA features recover the direction of the local update. Their
signed alignment is positive, while the shuffled-training control's
alignment is indistinguishable from zero. As with state, the raw update
is too large and the matched score is negative.
Validation scaling gives a small positive score on standard blocks,
below the state score. The motion view has the largest alignment and
also the largest updates. Its shuffled-training control keeps part of
that alignment. No view has a positive scaled score on either transfer
split (Table~\ref{tab:gpu-visual-recovery}).

\WorkstationVisualRecoveryTable

\paragraph{Scale of the recovered signal.}
Table~\ref{tab:gpu-recovery-scale} reports the raw and scaled scores
on standard blocks and the scaled visual score as a share of the
fitted state score on the same roots. A separate normalization uses
a full-information ceiling. By the projection in
Proposition~\ref{prop:projection}, and by conditional variance
decomposition within each bulk mechanism,
\begin{equation}
 \E_R[G_X(R)]\ \le\ \E_P[Z^2]\
 \le\ C_{\rm full}:=\E_{R,W}\!\left[\Var_P(B_A\mid R,W)\right].
 \label{eq:full-info-ceiling}
\end{equation}
This ceiling can exceed the recoverable gain for either sensor.
The ratio to fitted state recovery in Table~\ref{tab:gpu-recovery-scale}
reflects both sensing and fitting error.

\WorkstationRecoveryScaleTable

\paragraph{What the visual readout diagnostic establishes.}
Grouped cross-validation within the training split found that a
linear head on the frozen V-JEPA components could predict the probe
reading and motion. Predicting the reading from the registered
$k$-means bins was much less accurate (Table~\ref{tab:gpu-visual-readout}).
This shows that binning can discard evidence available in the features.
The size of its contribution to the held-out reward gap requires a
live comparison. The oracle sensing identity concerns the local
counterfactual update under nested observations. Decodability of the
probe bit cannot estimate that identity for the state and video
channels used here. The drag readout ran before the freeze. The press
and near readouts and the bin diagnostic were added after scoring.

\WorkstationVisualReadoutTable

\paragraph{System cost.}
The encoder accounts for most post-probe visual processing time,
followed by CPU preprocessing. Table~\ref{tab:gpu-visual-cost}
reports those costs alongside the time to acquire the probe clip
and to run the decision heads.

\WorkstationVisualCostTable

\subsection{Stage 2: fresh test of joint training}
\label{app:a6000-stage2}

\begin{figure*}[t]
\centering
\includegraphics[width=\textwidth]{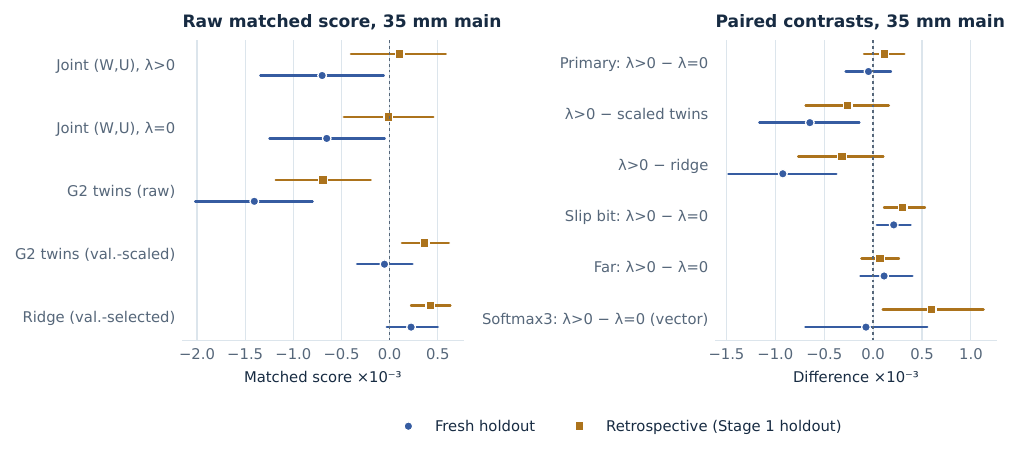}
\caption{Sensitivity of the joint-model result on standard blocks.
(a) Matched scores for the joint model and the state baselines.
(b) Paired contrasts show how the effect of the extra loss varies
with the readout and target decoder. Gold squares reuse the Stage~1
groups. Whiskers show pointwise group-bootstrap intervals.
Table~\ref{tab:gpu-stage2-recovery} gives the transfer scores.}
\label{fig:gpu-stage2-recovery}
\end{figure*}

\begin{figure*}[t]
\centering
\includegraphics[width=.88\textwidth]{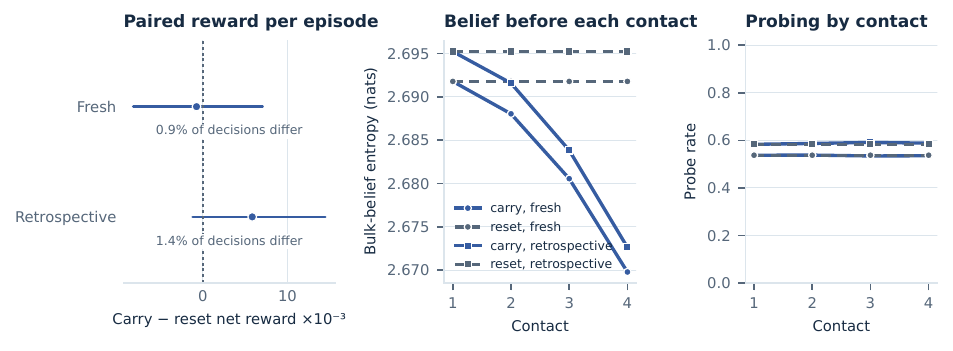}
\caption{Why carry and reset behave similarly with the learned bulk
slots. (a) Within-cohort paired reward contrasts. (b) Posterior
entropy by contact. The three updates before the final contact
barely move the learned posterior. (c) Probe rate by contact.
The retrospective rows and curves reuse Stage~1 control groups.
Table~\ref{tab:gpu-stage2-control} gives the exact comparisons.}
\label{fig:gpu-stage2-control}
\end{figure*}

\WorkstationStageTwoRecoveryTable

\WorkstationStageTwoVideoTable

\WorkstationStageTwoControlTable

\WorkstationStageTwoDiagnosticsTable

\paragraph{Registration and fresh cohorts.}
A separate registration fixes the joint model of
Eq.~\eqref{eq:fract-training}, its selection rules and the scoring
plan. Development used only the training and validation splits. A
screen on one seed chose 16 bulk slots for $W$, 4 local slots for $U$
and width 128. A grid over $\lambda\in\{0,0.5,1,2,5,10\}$ chose
$\lambda=1$ by validation matched score, and both finalists were refit
on training seeds 101, 202 and 303. The checkpoints, transforms, code
and scoring plan were hashed before any fresh shard was generated.
The fresh cohorts use the unchanged fixture with new seeds. They
contain 120 standard groups of 128 roots, 40 groups that replay 40 of
those groups' visible roots and bulk draws on the 2\,mm field, 40
short-wide groups and 40 control groups. The marginal audit passed on
every fresh cohort. Rows that reuse the Stage~1 holdouts are labelled
retrospective.

\paragraph{Recovery on fresh groups.}
Both primary joint fits have positive alignment and negative
matched scores on standard blocks. The paired-loss effect is
inconclusive, and the scaled twins and ridge score higher on the
same fresh roots. Adding the observation likelihood lowers squared
update magnitude and improves the matched score against the
unregularized counterpart across standard, short-wide and
short-field splits. The slip-bit fit shows a positive paired-loss
contrast on standard blocks and uncertain absolute recovery
(Figure~\ref{fig:gpu-stage2-recovery} and
Tables~\ref{tab:gpu-stage2-recovery} and~\ref{tab:gpu-stage2-diagnostics}).

\paragraph{Calibration under transfer.}
The gate improves matched scores against geometry features alone
on each fresh split, and the gated model's absolute score is
positive on fresh short-wide groups. Scaled twins and slip-bit
fits also recover positive signal there. All fits score below zero
in point estimate on the short field, and the primary model loses
signed alignment. The scale comparison shares visible roots, bulk
mechanics and commands. Pad averaging changes the effective
variation as well as the field's correlation length
(Table~\ref{tab:gpu-stage2-diagnostics}).

\paragraph{Visual signal and readout controls.}
One frozen V-JEPA~2.1 pass gives a pooled token mean and a mean over
patches containing block pixels. The region covers about a third
of the patch grid, with a mask available for each tubelet. Both views
have a within-mechanism training shuffle. The pooled bins preserve
alignment, and their smaller updates improve on the Stage~1
pooled twins evaluated on the same fresh roots. The pooled and
regional fits give no positive gain over their shuffled controls
on the standard groups. A supervised reading decoder remains a
direct test of the proposed bottleneck
(Table~\ref{tab:gpu-stage2-video}).

\paragraph{What carries over in live control.}
Calibration likelihood selects the backbone before held-out scoring.
Live slip-bit and target heads fit the actual continuations with
that backbone locked. On fresh four-contact episodes, the learned
posterior changes little, so retaining or resetting it usually
gives the same decisions and the paired reward interval spans zero.
Stage~1 uses the supervised mechanics prior and estimates a clear
benefit of carryover within that model. The different likelihoods
and test cohorts make this a comparison of within-model effects.
The masking audit randomizes unrevealed outcomes and leaves decisions,
posteriors and rewards unchanged
(Figure~\ref{fig:gpu-stage2-control} and
Tables~\ref{tab:gpu-belief} and~\ref{tab:gpu-stage2-control}).

\paragraph{Retrospective check.}
Scoring the frozen fits on the earlier groups again yields an
inconclusive paired-loss effect and learned-belief carryover benefit,
and poor short-field recovery. The fresh short-wide gate contrast
and fresh pooled-versus-shuffle contrast are inconclusive on
those earlier cohorts. Most absolute scores on earlier standard
blocks are higher than on fresh standard blocks. Reproducing the
original twin and ridge scores checks the scorer on known roots
(Table~\ref{tab:gpu-stage2-diagnostics}).

\paragraph{Execution and provenance.}
After two workstation crashes, shard, clip and feature integrity
checks passed. A checkpointed driver completed encoding with the
frozen encoder. Its output matched the original driver bitwise on
the equivalence set. Models, transforms, selection and scoring
remained frozen. The compute report sums GPU process time across
cards and excludes work lost in the crashes. Batch-one inference
and decision latencies are reported separately
(Table~\ref{tab:gpu-stage2-compute}).

\WorkstationStageTwoComputeTable

%% file: tables/study_decision_diagnostics.tex
\begin{table}[H]
\centering
\small
\caption{ContactField decision diagnostics at 35\,mm (120 groups, 480 roots)
and paired 2\,mm transfer (40 groups, 160 roots). Both payoff estimates use
object-group bootstrap 95\% intervals. Empirical loss is the optimal payoff
lost upon projecting the two-bit reading onto the silhouette. The cross-fit
column gives the paired reward difference of learned rules on disjoint
mechanisms. The screen column is the fraction of roots for which the
silhouette cannot cover its effective probe cost under the empirical law.}
\label{tab:decision-compression}
\begin{tabular}{llrrr}
\toprule
Field scale & Probe & Empirical loss & Cross-fit fine $-$ coarse & Screened \\
\midrule
35 mm & Drag & $0.0046$ [$0.0035$, $0.0058$] & $0.0012$ [$-0.0006$, $0.0034$] & 11.9\% \\
35 mm & Press & $0.0035$ [$0.0022$, $0.0049$] & $0.0000$ [$-0.0019$, $0.0014$] & 20.4\% \\
2 mm & Drag & $0.0041$ [$0.0012$, $0.0082$] & $-0.0035$ [$-0.0102$, $0.0027$] & 28.7\% \\
2 mm & Press & $0.0021$ [$0.0006$, $0.0045$] & $0.0000$ [$0.0000$, $0.0000$] & 41.2\% \\
\bottomrule
\end{tabular}
\end{table}